\documentclass{article}
\usepackage{iclr2027_conference,times}

\usepackage{amsmath,amsfonts,bm}

\def\eqref#1{equation~\ref{#1}}

\def\1{\bm{1}}

\DeclareMathAlphabet{\mathsfit}{\encodingdefault}{\sfdefault}{m}{sl}
\SetMathAlphabet{\mathsfit}{bold}{\encodingdefault}{\sfdefault}{bx}{n}

\usepackage[table]{xcolor}
\usepackage{amsmath,amssymb,amsthm,booktabs,multirow,graphicx,array,adjustbox}
\usepackage{tikz,pgfplots}
\pgfplotsset{compat=1.17}
\usetikzlibrary{arrows.meta,calc,fit,positioning,shapes.geometric,backgrounds}
\usepgfplotslibrary{groupplots}
\usepackage{microtype}
\usepackage[skip=4pt]{caption}
\usepackage{hyperref,url,algorithm,algorithmic,enumitem,soul}
\usepackage{placeins}
\definecolor{linknavy}{HTML}{1F3A68}
\hypersetup{colorlinks=true,linkcolor=linknavy,citecolor=linknavy,urlcolor=linknavy}
\setlist[itemize]{topsep=2pt,itemsep=2pt,parsep=0pt}
\AtBeginDocument{\setlength{\abovedisplayskip}{5pt plus 1pt minus 1pt}\setlength{\belowdisplayskip}{5pt plus 1pt minus 1pt}}
\newcommand{\method}{\textsc{LR-JEPA}}
\definecolor{figline}{HTML}{2B2B2B}
\definecolor{figblue}{HTML}{BCD3E0}
\definecolor{figbluebg}{HTML}{E4ECF2}
\definecolor{figorange}{HTML}{E8B08F}
\definecolor{figorangebg}{HTML}{F8EDD8}
\definecolor{figgreen}{HTML}{9CC9B1}
\definecolor{figpurple}{HTML}{D7C2D2}
\definecolor{figgrey}{HTML}{F2F2F2}
\definecolor{figgreybg}{HTML}{F1EEF0}
\definecolor{tabpos}{HTML}{5FAF7F}
\definecolor{tabneg}{HTML}{E06C5A}
\definecolor{oursframe}{HTML}{2F6DB5}
\definecolor{obscol}{HTML}{F3D5C3}
\definecolor{actcol}{HTML}{FAEDE4}
\definecolor{termcol}{HTML}{C9E2D5}
\newcommand{\obsx}[1]{{\sethlcolor{obscol}\hl{#1}}}
\newcommand{\actx}[1]{{\sethlcolor{actcol}\hl{\textit{#1}}}}
\newcommand{\termx}[1]{{\sethlcolor{termcol}\hl{#1}}}

\newcommand{\shref}[2]{}

\newtheorem{proposition}{Proposition}



\newcolumntype{G}{c|}
\newlength{\grprowh}
\newcommand{\rotlabel}[2]{\setlength{\grprowh}{\arraystretch\normalbaselineskip}%
  \rotatebox[origin=c]{90}{\parbox{\dimexpr#1\grprowh-3pt\relax}{\centering\scriptsize\linespread{0.9}\selectfont#2}}}
\newcommand{\grplabel}[3][]{\multirow{-#2}{*}{\rotlabel{#2}{\ifx b#1\bfseries\fi#3}}}

\title{Language-Reasoning JEPA: A Latent\\World Model for Planning over Language}
\iclrfinalcopy
\author{Filipe Laitenberger, Patrick Haller \& Alan Akbik\\
Humboldt-Universit\"at zu Berlin\quad \texttt{filipe.laitenberger@hu-berlin.de}}

\begin{document}
\maketitle

\begin{abstract}
Language models solve reasoning problems by generating one step after another, each according to its likelihood, without an explicit prediction of what a step would lead to before it is taken. In visual planning, such predictions are provided by action-conditioned joint-embedding predictive architectures (JEPAs), which predict the latent representation of the state that follows an action, so that a planner can search for actions with an outcome close to the goal. In this paper, we transfer this approach to language, where a single sentence reveals only part of the problem state and where many different sentences can describe the same state. We introduce Language-Reasoning JEPA (\method{}), which treats each derivation step as an action and is trained from scratch to predict the embedding of the sentence that results from the step. Its energy head is trained jointly by temporal-difference learning and estimates how many steps remain until the problem is solved. At test time, a planner imagines the outcomes of candidate step sequences in latent space and executes the first step of the sequence for which the imagined states receive the lowest energy. We evaluate the method on chains of deductions and on arithmetic over dependency graphs, both presented entirely as text. \method{} solves all deduction problems with few unnecessary steps, including problems considerably longer than those seen during training, whereas language models trained on the same solutions are optimal at the trained lengths and rarely solve the longer problems within the same step budget. The latent space is informative for planning even without this head, since a planner that only minimizes the distance to the embedding of the solved problem solves more arithmetic problems than a random policy and than an untrained network. These results are a first step toward world models with which the consequences of a reasoning step can be evaluated before the step is taken.

\end{abstract}

\begin{center}
\vspace{-0.6em}
{\small Code: \href{https://github.com/Thiggel/lr-jepa}{\texttt{github.com/Thiggel/lr-jepa}}\quad Checkpoints: \href{https://hf.co/flaitenberger/lr-jepa}{\texttt{hf.co/flaitenberger/lr-jepa}}}
\vspace{-0.6em}
\end{center}

\begin{figure}[!h]
\centering
\includegraphics[width=\linewidth]{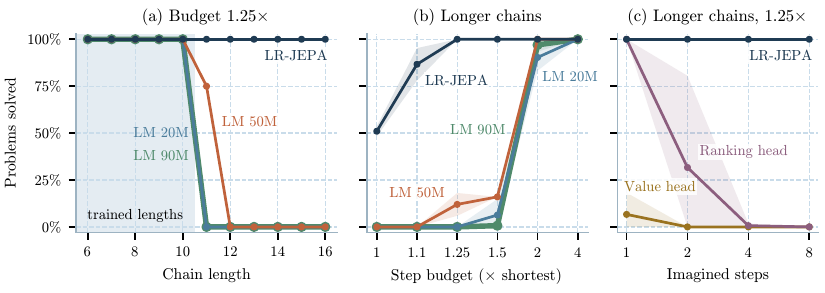}
\caption{Accuracy of \method{}, which plans with an energy head trained by temporal-difference learning, and of language models on chains of deductions. (a) Problems solved within 1.25 times the shortest number of steps, where the shaded region marks the trained lengths. (b) Accuracy on the longer chains (11 to 16 layers) for different step budgets. (c) Accuracy on the same chains at a budget of 1.25 for different numbers of imagined steps, compared with a state-value head and the energy head of \method{} on a frozen language model. In (a) and (b), \method{} plans two steps ahead.}
\label{fig:acclen}
\end{figure}

\section{Introduction}
\label{sec:intro}

Many reasoning problems can be solved only by a sequence of steps, in which each step changes what is known and thereby determines which steps are possible afterwards. Language models approach such problems by writing the steps as text, where each continuation is sampled or chosen according to its probability, and post-training with reinforcement learning further increases the probability of successful continuations \citep{openai2024o1,deepseek2025r1}. Although this approach is effective, sampled chains of thought often revisit earlier states or contradict themselves \citep{wang2023selfconsistency,chen2025overthinking,yue2025rlvrlimits}, and a standard language model is not trained to predict explicitly what state a step would lead to before the step is taken.

In robotics and visual planning, this kind of prediction is provided by a world model, which is a network that predicts how the state of an environment changes after an action. A joint-embedding predictive architecture (JEPA) is a world model of this kind that predicts the next state as a vector in a learned latent space, so that no image has to be generated. Given an image of the goal, a planner can imagine the outcomes of many action sequences in this latent space, compare them with the representation of the goal, and execute the first action of the best sequence \citep{lecun2022path,assran2025vjepa2,zhou2024dinowm,leworldmodel2026}.

In this paper, we examine whether the same approach can be used for reasoning in language. For this purpose, we regard text as a sequence of observations of an underlying problem state. A derivation step is an action, and the sentence that results from this step is its observed effect. Compared with images, this setting leads to two difficulties. First, an image often shows the entire scene, whereas a sentence describes only a small part of the problem state, so that the state has to be inferred from the history of the text. Second, a model that predicts the next latent state correctly does not necessarily have a latent space in which distances are meaningful for planning, because the same predictions are possible in a transformed space in which a different state lies closest to the goal (Proposition~\ref{prop:ambiguity}). It is therefore an empirical question whether a JEPA trained on text can be used for planning.

To investigate this question, we introduce Language-Reasoning JEPA (\method{}), which is trained from scratch to predict the embedding of the sentence that results from a step. Since a model could trivially solve this task by assigning the same embedding to every text, we train it with the LeJEPA recipe \citep{lejepa2025}, in which the regularizer SIGReg keeps the distribution of the embeddings close to a Gaussian. Jointly with this world model, we train an energy head by temporal-difference learning, a small network that estimates how many steps remain until the goal is reached \citep{lecun2022path}. At test time, a sampling-based search \citep{pinneri2020icem} finds the sequence of admissible steps for which the imagined states receive the lowest energy. When the head is removed, the same search minimizes the distance to the embedding of the solved problem, as in recent world models for visual planning \citep{leworldmodel2026}.

We study \method{} in two synthetic environments that are presented entirely as text. In the first environment, a conclusion has to be derived through a chain of rules that simulates a finite-state automaton (FSA), while the second environment consists of arithmetic problems over dependency graphs in the style of iGSM \citep{igsm2025}. In both environments, every policy chooses from the same set of admissible steps, so that the difficulty lies in selecting the right one. We compare \method{} with several kinds of language models trained on the same solutions, some of which additionally use search or a learned value or ranking head.

Our experiments lead to three main observations. First, \method{} solves every deduction problem with few unnecessary steps, both at the trained lengths and on considerably longer chains (Figure~\ref{fig:acclen}), whereas token-level language models are optimal at the trained lengths and solve only a small fraction of the longer problems within the same step budget. Second, the accuracy of \method{} is preserved when the search looks further ahead, whereas it declines when the same energy head is trained on a frozen language model, which then solves the longer chains only when it looks one step ahead. Third, the latent space is informative for planning even without the energy head, since planning by latent distance alone solves more arithmetic problems than a random policy and than an untrained network, although language models trained on gold solutions perform better on this task. Taken together, these observations suggest that planning in latent space, which has so far mainly been studied for images and robots, can also be applied to reasoning in language.

\newpage

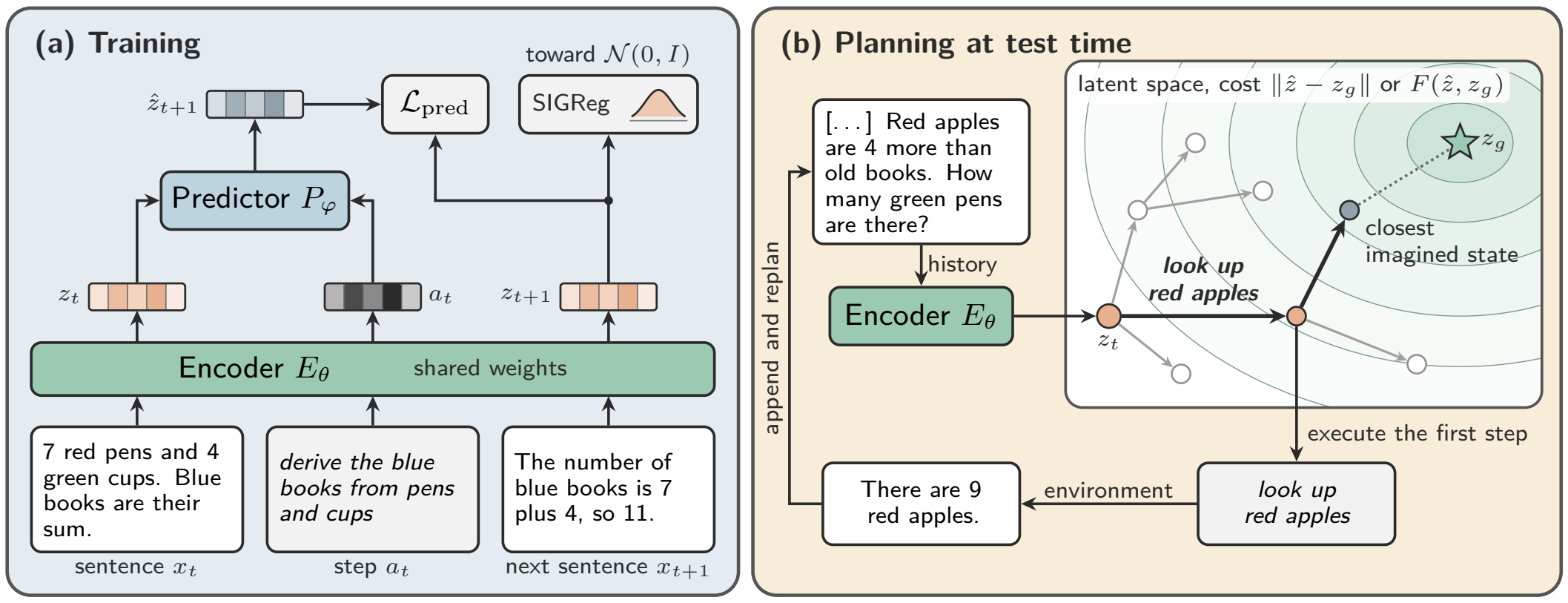
\begin{figure}[t]
\centering
\begin{adjustbox}{max width=\linewidth}\providecommand{\figsf}{\fontfamily{lmss}\selectfont}
\begin{tikzpicture}[
  font=\figsf\footnotesize,
  line width=0.8pt,
  box/.style={draw=figline, rounded corners=3pt, minimum height=0.6cm, align=center, inner sep=3pt},
  card/.style={box, fill=white, text width=1.95cm, minimum height=1.3cm, font=\figsf\scriptsize, align=left, inner sep=3.5pt,
    execute at begin node={\hyphenpenalty=10000\exhyphenpenalty=10000\linespread{0.95}\selectfont}},
  acard/.style={card, fill=figgrey, font=\figsf\itshape\scriptsize},
  enc/.style={box, fill=figgreen, minimum width=1.9cm},
  pred/.style={box, fill=figblue, minimum width=1.9cm},
  loss/.style={box, fill=figgrey, minimum width=1.1cm},
  vec/.style={draw=figline, line width=0.6pt, minimum width=1.0cm, minimum height=0.28cm, inner sep=0pt, rounded corners=1pt,
    path picture={\foreach \i/\c in {0/35,1/85,2/55,3/100,4/25} {
      \fill[#1!\c!white] ($(path picture bounding box.south west)+(\i*0.2,0)$) rectangle ++(0.2,0.28);}
      \foreach \i in {1,...,4} {\draw[line width=0.35pt, figline!70] ($(path picture bounding box.south west)+(\i*0.2,0)$) -- ++(0,0.28);}}},
  arr/.style={-{Stealth[length=4.5pt,width=4pt]}, draw=figline, line width=0.8pt},
  lab/.style={font=\figsf\scriptsize, text=figline, inner sep=1.5pt},
  tag/.style={font=\figsf\scriptsize, text=figline, inner sep=1.5pt},
  ptitle/.style={font=\figsf\bfseries\small, text=figline},
  panel/.style={rounded corners=7pt, line width=1.0pt, draw=figline!80},
  pt/.style={circle, draw=figline, line width=0.6pt, minimum size=5.5pt, inner sep=0pt},
  ghost/.style={draw=figline!45, line width=0.7pt, -{Stealth[length=3.5pt,width=3pt]}},
  gpt/.style={pt, fill=white, draw=figline!50},
  best/.style={draw=figline, line width=1.2pt, -{Stealth[length=5pt,width=4.5pt]}},
]
\node[card] (st) at (1.2,0.75) {7 red pens and 4 green cups. Blue books are their sum.};
\node[acard] (it) at (3.65,0.75) {derive the blue books from pens and cups};
\node[card] (sn) at (6.1,0.75) {The number of blue books is 7 plus 4, so 11.};
\node[tag, below=0pt of st] {sentence $x_t$};
\node[tag, below=0pt of it] {step $a_t$};
\node[tag, below=0pt of sn] {next sentence $x_{t+1}$};
\node[box, fill=figgreen, minimum width=7.1cm, minimum height=0.55cm] (E) at (3.65,2.0) {};
\node[font=\figsf\footnotesize] at (2.425,2.0) {Encoder $E_\theta$};
\node[tag] at (4.875,2.0) {shared weights};
\node[vec=figorange, label={[lab]left:$z_t$}] (zt) at (1.2,2.75) {};
\node[vec=figline, label={[lab]right:$a_t$}] (at) at (3.65,2.75) {};
\node[vec=figorange, label={[lab]left:$z_{t+1}$}] (zn) at (6.1,2.75) {};
\foreach \x/\c in {1.2/st, 3.65/it, 6.1/sn} {\draw[arr] (\c.north) -- (\x,1.72); \draw[arr] (\x,2.28) -- (\x,2.61);}
\node[pred] (P) at (2.425,3.75) {Predictor $P_\varphi$};
\draw[arr] (zt.north) |- (P.west);
\draw[arr] (at.north) |- (P.east);
\node[vec=figblue!70!figline, label={[lab]left:$\hat z_{t+1}$}] (zh) at (2.425,4.75) {};
\draw[arr] (P) -- (zh);
\node[loss] (L) at (4.3,4.75) {$\mathcal{L}_{\mathrm{pred}}$};
\draw[arr] (zh) -- (L);
\node[loss, minimum width=1.85cm] (SR) at (6.1,4.75) {};
\node[lab, anchor=west] at ($(SR.west)+(0.08,0)$) {SIGReg};
\begin{scope}[shift={($(SR.east)+(-0.42,-0.17)$)}]
  \fill[figorange!70] plot[domain=-0.28:0.28, samples=25] (\x, {0.32*exp(-26*\x*\x)}) -- cycle;
  \draw[figline, line width=0.6pt] plot[domain=-0.28:0.28, samples=25] (\x, {0.32*exp(-26*\x*\x)});
  \draw[figline!60, line width=0.4pt] (-0.3,0) -- (0.3,0);
\end{scope}
\draw[arr] (zn.north) -- (SR.south);
\fill[figline] (6.1,3.75) circle (1.3pt);
\draw[arr] (6.1,3.75) -| (L.south);
\node[tag, anchor=south] at (SR.north) {toward $\mathcal{N}(0, I)$};
\node[card, text width=2.0cm] (s0) at (9.35,4.05) {[\dots] Red apples are 4 more than old books. How many green pens are there?};
\node[enc] (E0) at (9.35,2.55) {Encoder $E_\theta$};
\draw[arr] (s0) -- node[tag, right] {history} (E0);
\def\px{10.85}\def\py{1.6}\def\qx{15.8}\def\qy{5.2}
\coordinate (g) at (14.95,4.35);
\fill[white, rounded corners=5pt] (\px,\py) rectangle (\qx,\qy);
\begin{scope}
  \clip[rounded corners=5pt] (\px,\py) rectangle (\qx,\qy);
  \foreach \r/\c in {3.9/5, 3.1/10, 2.4/16, 1.7/24, 1.1/34, 0.55/50} {\fill[figgreen!\c!white] (g) ellipse ({\r} and {0.75*\r});}
  \foreach \r in {3.9, 3.1, 2.4, 1.7, 1.1, 0.55} {\draw[figgreen!70!figline, line width=0.3pt] (g) ellipse ({\r} and {0.75*\r});}
\end{scope}
\draw[figline!80, line width=0.8pt, rounded corners=5pt] (\px,\py) rectangle (\qx,\qy);
\node[tag, anchor=north west, align=left, fill=white, fill opacity=0.85, text opacity=1, rounded corners=2pt] at (\px+0.06,\qy-0.06) {latent space, cost $\lVert \hat z - z_g\rVert$ or $F(\hat z, z_g)$};
\node[pt, fill=figorange, minimum size=7pt] (z0) at (11.3,2.55) {};
\node[lab, anchor=north] at (z0.south) {$z_t$};
\draw[arr] (E0) -- (z0);
\node[star, star points=5, star point ratio=2.3, draw=figline, fill=figgreen, line width=0.6pt, minimum size=11pt, inner sep=0pt] (zg) at (g) {};
\node[lab, anchor=west] at ($(zg.east)+(0.02,0)$) {$z_g$};
\node[gpt] (b1) at (11.6,3.65) {};
\node[gpt] (b2) at (12.2,4.35) {};
\node[gpt] (b3) at (12.9,3.85) {};
\node[gpt] (d1) at (12.05,1.95) {};
\node[gpt] (a3) at (14.5,2.05) {};
\draw[ghost] (z0) -- (b1); \draw[ghost] (b1) -- (b2); \draw[ghost] (b1) -- (b3);
\draw[ghost] (z0) -- (d1);
\node[pt, fill=figorange] (a1) at (13.25,2.55) {};
\node[pt, fill=figblue!70!figline] (a2) at (13.8,3.65) {};
\draw[ghost] (a1) -- (a3);
\draw[best] (z0) -- (a1);
\draw[best] (a1) -- (a2);
\draw[figline!70, densely dotted, line width=0.8pt] (a2) -- (zg);
\node[lab, anchor=south, font=\figsf\itshape\bfseries\scriptsize, align=center] at ($(z0)!0.5!(a1)+(0,0.05)$) {look up\\red apples};
\node[lab, anchor=north west, align=left] at ($(a2)+(0.1,-0.02)$) {closest\\imagined state};
\node[acard, text width=1.8cm, minimum height=0.85cm, align=center] (ex) at (13.25,0.6) {look up red apples};
\draw[arr] (a1) -- (ex.north);
\node[tag, anchor=west] at (13.3,1.32) {execute the first step};
\node[card, text width=1.8cm, minimum height=0.85cm, align=center] (ob) at (9.35,0.6) {There are 9 red apples.};
\draw[arr] (ex) -- node[tag, above] {environment} (ob);
\draw[arr] (ob.west) -- (7.98,0.6) -- node[tag, sloped, above, pos=0.5] {append and replan} (7.98,4.05) -- (s0.west);
\begin{scope}[on background layer]
  \draw[panel, fill=figbluebg] (-0.15,-0.35) rectangle (7.45,5.75);
  \draw[panel, fill=figorangebg] (7.6,-0.35) rectangle (16.0,5.75);
\end{scope}
\node[ptitle, anchor=north west] at (0.0,5.65) {(a) Training};
\node[ptitle, anchor=north west] at (7.75,5.65) {(b) Planning at test time};
\end{tikzpicture}\end{adjustbox}
\caption{Overview of \method{}. (a) During training, the encoder embeds each sentence and each candidate step, and the predictor estimates the embedding of the next sentence from them. SIGReg prevents all embeddings from collapsing to the same vector. (b) At test time, the planner imagines the consequences of candidate steps in latent space and executes the first step of the sequence with imagined states closest to the goal embedding. It then observes the true consequence and plans again.}
\label{fig:method}
\end{figure}

\section{Related work}
\label{sec:background}

\paragraph{Latent world models and planning with JEPAs}
Model-based agents learn a simulator of their environment and use it to plan, as in latent world models \citep{ha2018world,hafner2019planet,hafner2020dreamer}, MuZero \citep{schrittwieser2020muzero} and TD-MPC2 \citep{hansen2024tdmpc2}. A joint-embedding predictive architecture (JEPA) computes its prediction loss between latent representations \citep{lecun2006tutorial,lecun2022path,assran2023ijepa,bardes2024vjepa}, and it becomes a latent world model when the predictor additionally receives an action as input. For example, V-JEPA~2 plans robotic manipulation by comparing imagined futures with a goal image \citep{assran2025vjepa2}, and DINO-WM plans over frozen visual features \citep{zhou2024dinowm}. LeWorldModel trains such a model end to end from pixels with SIGReg, the regularizer that was introduced with LeJEPA \citep{leworldmodel2026,lejepa2025}. These planners operate on images in which the whole scene is visible, so that the distance between two latent vectors can approximate the distance between two states. In language, however, a single sentence describes only a fragment of a derivation, and the same state can be expressed in many wordings. We therefore define the state as an equivalence class of histories (Section~\ref{sec:framework}) and test empirically whether latent distances are useful for planning.

\paragraph{Learned costs on latent states}
As an alternative to a distance, a planner can use a learned value function to score latent states. TD-JEPA learns latent-predictive representations with temporal-difference targets \citep{bagatella2026tdjepa}, and related work trains value functions or plans over latent actions on JEPA representations \citep{destrade2026value,ldad2025}. Our energy head is likewise trained by temporal-difference learning, for which we use implicit Q-learning \citep{kostrikov2022iql} and relabel goals to states that were reached later in the same trajectory, as in hindsight experience replay \citep{andrychowicz2017her}. In an ablation, we train the same head with the pairwise loss known from preference learning \citep{bradleyterry1952,christiano2017preferences}, which is related to goal-conditioned supervised and contrastive learning \citep{ghosh2021gcsl,eysenbach2022contrastive}, and we also evaluate a quasimetric parametrization \citep{wang2023qrl}.

\paragraph{Search and latent reasoning in language models}
Many methods improve the reasoning of language models \citep{brown2020language} through search at test time, where the language model generates possible continuations and a verifier or the model itself scores partial derivations \citep{yao2023tot,hao2023rap,lightman2023verify,feng2023alphazero,lample2022htps,zelikman2024quietstar,lehnert2024searchformer,gandhi2024sos}. Similarly, some agents use a language model to predict in text how a web page or a chain of reasoning steps will change \citep{chae2025wma,xiong2025swap}. Looped transformers increase the computation at test time by applying the same block several times \citep{dehghani2018universal,giannou2023looped,geiping2025recurrent}. Other methods move a part of the reasoning from tokens to latent vectors, for example through continuous thoughts \citep{hao2024coconut}, autoregression over sentence embeddings \citep{lcm2024}, the prediction of embeddings during finetuning \citep{huang2025llmjepa} or a latent reasoner that is paired with a decoder \citep{jepareasoner2026}. Furthermore, semantic world models answer questions about future observations \citep{berg2025swm}, and \citet{monea2026separation} argue that the representation of the state should be separated from next-token prediction, which \method{} implements at the level of reasoning steps. Agents for choice-based text games also score a list of textual actions given a textual state \citep{he2016drrn,hausknecht2020jericho,yao2020calm}. To our knowledge, none of these methods searches over an action-conditioned latent dynamics model of language at test time.

\paragraph{Length generalization}
Models that are trained to predict the next token on short problems often fail on longer ones, which has been observed in arithmetic, compositional tasks and planning \citep{anil2022length,dziri2023faith,zhou2024length,bachmann2024pitfalls,valmeekam2023planbench}. For this reason, we train every model on short problems and additionally test it on longer ones.

\section{Language-Reasoning JEPA}
\label{sec:approach}

This section first formalizes reasoning over text as a decision process and then describes the world model, the search over imagined states, and the energy head, a learned planning cost that replaces the goal distance (Figure~\ref{fig:method}).

The model operates on problems in which every action is a short sentence from a finite set that is given with the problem. The environment executes the operation that the sentence describes and appends a sentence with the result, which we call the consequence, to the history. During training, the data generator additionally executes a sample of the other admissible actions at every position of a demonstrated solution and continues some of these alternatives for several steps. These alternatives provide counterfactual transitions for the predictor and pairs for the ranking constraints, and they are not available to any model at test time.

\subsection{Reasoning as a partially observed decision process}
\label{sec:framework}

The state of a reasoning problem, for example the set of facts that have been derived so far, is never given explicitly in a text and has to be inferred from the sentences. We therefore model reasoning over text as a partially observed decision process $\mathcal{M}$ with semantic state $s_t$, semantic action $u_t$, language observation $x_t$ and language action $a_t$, where a map $\alpha(a_t)=u_t$ assigns to each action sentence the operation that it describes. The agent observes only the history $h_t=(x_0,a_0,x_1,\ldots,a_{t-1},x_t)$. Since many different texts can describe the same situation, we define the state through its possible futures, following predictive state representations \citep{littman2001predictive,singh2004predictive}. Let $Y$ collect future task-relevant observations and terminal outcomes, $C$ future costs and $A$ future sets of feasible actions up to the horizon $\tau$. Two histories are \emph{predictively equivalent} when every policy over actions that are admissible from both induces the same distribution over futures,
\begin{equation}
h \sim_{\mathrm{pred}} h'
\;\Longleftrightarrow\;
\mathcal{L}_{\pi}(Y_{t+1:\tau},C_{t:\tau},A_{t:\tau}\mid h)
=\mathcal{L}_{\pi}(Y_{t+1:\tau},C_{t:\tau},A_{t:\tau}\mid h')
\quad\forall\pi,
\label{eq:predictive-equivalence}
\end{equation}
where $\mathcal{L}_{\pi}(\,\cdot\mid h)$ denotes the joint distribution of these future variables when the actions after $h$ are chosen by the policy $\pi$, and $\pi$ ranges over all policies, which may be stochastic and depend on the history, that select only actions admissible after both $h$ and $h'$. The reasoning state is the equivalence class $q(h)=[h]_{\sim_{\mathrm{pred}}}$. Histories with identical futures therefore belong to the same state regardless of their wording, and they have the same value under every policy (Proposition~\ref{prop:sufficiency}, Appendix~\ref{app:proofs}).

Because the observed consequences of actions determine which histories are equivalent, a model that is trained to predict these consequences is a natural candidate for learning the reasoning state, and this prediction is the training signal of an action-conditioned JEPA. Our environments are deterministic and have a finite horizon, so that executing $a$ from $h$ appends exactly one consequence, and we denote the resulting successor history by $T(h,a)$.

\subsection{Latent dynamics}
\label{sec:backbone}

The world model consists of two causal Transformers. The encoder $E_\theta$ maps the tokens of a history $h$ to hidden states, and its last hidden state is used as the reasoning state $z_h$. The same encoder also represents each candidate action in the context of the history. The predictor $P_\varphi$ then receives the state and the action and produces an estimate of the state that follows the action, which we call the imagined successor,
\begin{equation}
z_h=E_\theta(h),\qquad z_a=E_\theta(a\mid h),\qquad
\widehat z_{h,a}=P_\varphi\!\big(z_h,\,z_a\big).
\label{eq:backbone}
\end{equation}
As in LeWM \citep{leworldmodel2026}, the target of the prediction is the encoding of the observed consequence by the same encoder. Both networks minimize the smooth-$\ell_1$ loss
\begin{equation}
\mathcal{L}_{\mathrm{pred}}
=\mathbb{E}_{(h,a)}\Big[\,\ell^{\mathrm{sm}}_{1}\big(\widehat z_{h,a}-E_\theta(T(h,a))\big)\Big]
\label{eq:pred}
\end{equation}
over demonstrated and counterfactual actions, so that the predictor learns the consequences of many different actions at the same state. All parameters of the encoder and the predictor are trained from scratch, without a pretrained language model.

An encoder that maps every history to one point would minimize Equation~\ref{eq:pred} trivially, which is known as collapse. To prevent this solution, we use the regularizer SIGReg \citep{lejepa2025}, which projects the embeddings of a batch onto random directions and penalizes, with the Epps-Pulley statistic, how much the distribution along each direction deviates from a standard Gaussian. The combined objective is
\begin{equation}
\mathcal{L}_{\mathrm{JEPA}}=\mathcal{L}_{\mathrm{pred}}+\lambda\,\mathcal{L}_{\mathrm{SIGReg}},
\label{eq:lejepa}
\end{equation}
for which we use $\lambda=1$ and 256 random projections over all encoded states. Appendix~\ref{app:protocol} describes the architecture in more detail.

\subsection{Predictive ambiguity}
\label{sec:ambiguity}

Latent planners compare imagined states by their distance to the goal. However, even a predictor without any error does not determine which of two states lies closer to the goal, as the following proposition states.

\begin{proposition}[Predictive ambiguity]
\label{prop:ambiguity}
Suppose $P(E(h),z_a)=E(T(h,a))$ on every realized transition, let $Z\subset\mathbb{R}^{d_z}$ be the realized latent states, and let $b:Z\to\mathbb{R}^{d_z}$ be any injection. Then $\widetilde E=b\circ E$ and $\widetilde P(b(z),z_a)=b(P(z,z_a))$ reproduce every realized transition, and a suitable $b$ reverses any strict goal-distance comparison among distinct realized states. (Proof in Appendix~\ref{app:proofs}.)
\end{proposition}

The proposition implies that accurate prediction alone does not guarantee that the goal distance used by visual JEPA planners \citep{assran2025vjepa2,leworldmodel2026} orders states correctly. Whether the architecture and SIGReg nevertheless lead to a useful latent space is an empirical question, which we address in Section~\ref{sec:results}.

\subsection{Goal-distance planning}
\label{sec:gdplanner}

We first consider a planner that uses the distance to a goal embedding and requires no additional training. As in visual JEPA planners, where the goal is given as an image, we provide the goal as an observation. For this purpose, we append to the current history $h$ the step $a^\star$ that derives the queried quantity and the sentence $o^\star$ that reports it, and after every executed step we encode the resulting text as $z_g=E_\theta(h\oplus a^\star\oplus o^\star)$. In FSA, several rules can conclude the target, in which case the cost is the minimum over their goal encodings. Starting from the current state, the predictor is applied repeatedly to a candidate sequence of actions $p=(a_1,\ldots,a_H)$, where each imagined state is the input for the next prediction. The cost of the sequence is the mean distance of the imagined states to the goal after layer normalization,
\begin{equation}
c(p)=\frac{1}{H}\sum_{i=1}^{H}\tfrac{1}{d_z}\big\|\mathrm{LN}(\widehat z_{i})-\mathrm{LN}(z_g)\big\|_1,\quad
\widehat z_{i}=P_\varphi\big(\widehat z_{i-1},z_{a_i}\big),\quad \widehat z_{0}=z_h.
\label{eq:gd}
\end{equation}
We minimize $c$ with iCEM, a variant of the cross-entropy method by \citet{pinneri2020icem}. This method repeatedly samples a population of action sequences and adapts the sampling distribution to those with the lowest cost, for which we use 128 sequences and three iterations (Appendix~\ref{app:protocol}). Every action of a sequence is drawn from the actions that are admissible after the preceding ones, while every state along the sequence is imagined by the predictor. After the search, the first action of the best sequence is executed, the environment returns its consequence, and the planning is repeated from the new history.

\subsection{Energy heads}
\label{sec:energyhead}

Since the goal distance is not guaranteed to order states correctly, \method{} plans with a learned cost. For this purpose, we train an MLP $F_\psi(z_h,z',z_g,k)$, called the energy head, which receives the current state $z_h$, a possibly imagined state $z'$ that is reached from it, a goal representation $z_g$ and a horizon $k$, and which returns a lower value for better states \citep{lecun2006tutorial,lecun2022path}. The head is trained jointly with the encoder and the predictor by adding its loss to Equation~\ref{eq:lejepa}.

We train the head with a temporal-difference (TD) objective, in which the estimate at one state is regressed toward the estimate at the next state. We interpret the negative energy as a value $V=-F_\psi(z_{h_0},z_t,z_g,1)$ with a reward of $-1$ per step, so that $-V$ estimates the discounted number of remaining steps. With $z_g$ set to the encoded terminal state of the demonstration, the head minimizes the expectile regression of implicit Q-learning \citep{kostrikov2022iql},
\begin{equation}
\mathcal{L}_{\mathrm{TD}}=\mathbb{E}_{t}\big[\,|\kappa-\mathbb{1}(\delta_t<0)|\,\delta_t^{2}\big],\quad
\delta_t=y_t-V(z_t),\quad y_t=-1+\gamma\,V(z_{t+1}),
\label{eq:td}
\end{equation}
with the expectile $\kappa=0.9$, the discount $\gamma=0.98$ and $y_t=-1$ at the final step. No gradient is propagated through the target $y_t$, whereas the target of the world model in Equation~\ref{eq:pred} remains the online encoding. Because scalar value targets change slowly early in training, the head additionally receives pairwise constraints over outcomes that the environment executed,
\begin{equation}
\mathcal{L}_{\mathrm{rank}}(\mathcal{C})
=\mathbb{E}_{(+,-)\sim\mathcal{C}}
\log\!\Big(1+e^{(F^{+}-F^{-}+m)/\beta}\Big),\quad
F^{\pm}=F_\psi\big(z_h,\widehat z^{\,\pm},z_g,k\big),
\label{eq:rank}
\end{equation}
with margin $m$ and temperature $\beta$. The scored endpoints $\widehat z^{\pm}$ are imagined by the predictor, while the label of a pair records which continuation the demonstration took. We use two sets of pairs. In the hindsight set $\mathcal{C}_{\mathrm{hind}}$, the goal is replaced by a state that was observed later in the same demonstration \citep{andrychowicz2017her}, so that the endpoint of the observed continuation must receive a lower energy than the counterfactual endpoints for every horizon $k$ up to the remaining length. In the goal-swap set $\mathcal{C}_{\mathrm{swap}}$, an endpoint must receive a lower energy with its own goal than with the goal of another problem. The complete loss of the head is therefore $\mathcal{L}_{\mathrm{TD}}+\mathcal{L}_{\mathrm{rank}}(\mathcal{C}_{\mathrm{hind}})+\mathcal{L}_{\mathrm{rank}}(\mathcal{C}_{\mathrm{swap}})$.

For the selection of steps, only the order of the candidate actions is relevant. To state this property, let $D^\star(h)$ be the smallest number of remaining actions in a deterministic problem with unit costs and finite $D^\star(h_0)$, and call $a$ optimal at $h$ if $D^\star(T(h,a))=D^\star(h)-1$.

\begin{proposition}[Local ordering suffices]
\label{prop:ordering}
If a learned score ranks, at every history reachable from $h_0$ by optimal actions, every optimal action strictly above every suboptimal one, then greedy selection reaches the goal in exactly $D^\star(h_0)$ actions. A score that differs from such a score by less than $\Delta/2$, where $\Delta>0$ is its smallest gap, has the same guarantee. (Proof in Appendix~\ref{app:proofs}.)
\end{proposition}

The optimal value decreases strictly with the number of remaining steps and therefore satisfies the premise, and by the second part of the proposition, a learned value with a sufficiently small error selects the same actions. However, Equation~\ref{eq:td} fits values only along demonstrations and does not ensure this bound at every history. The proposition states a sufficient condition for greedy selection and does not imply that greedy selection is preferable when this condition fails. If the learned score misorders the actions at a history, a search that imagines several steps and executes the first action of the best sequence can still choose an optimal action, provided that the score orders the imagined states further ahead correctly. Lookahead should therefore help most for scores that violate the premise, and we examine in Section~\ref{sec:lookahead} whether a deeper search is beneficial.

For comparison, we also train the same head with ranking constraints alone. This ranking head omits $\mathcal{L}_{\mathrm{TD}}$ and minimizes Equation~\ref{eq:rank} over $\mathcal{C}_{\mathrm{hind}}$, $\mathcal{C}_{\mathrm{swap}}$ and an additional feasibility set $\mathcal{C}_{\mathrm{feas}}$, in which feasible actions must receive a lower energy than infeasible ones.

The planner then performs the same search, in which the goal distance in Equation~\ref{eq:gd} is replaced by the mean energy $\frac{1}{H}\sum_{i=1}^{H}F_\psi(z_h,\widehat z_i,z_g,i)$ of the imagined states. For the comparison of search depths on iGSM, the scores are standardized at every depth and discounted, as described in Appendix~\ref{app:protocol}. The results with the ranking head use an earlier version of the world model, in which the targets are encoded by an exponential moving average of the encoder, and a beam search over the same objective (Algorithm~\ref{alg:plan}, Appendix~\ref{app:protocol}). The weights of all loss terms are listed in Appendix~\ref{app:protocol}.

\section{Experimental setup}
\label{sec:setup}

\paragraph{Environments}
Each environment is a deterministic generator that presents a problem as a set of prompt sentences, a list of admissible steps written as short sentences, and a goal statement. When a step is executed, its consequence is appended to the history. The episode ends when the model derives the sentence that answers the question in the prompt (Figure~\ref{fig:examples} in Appendix~\ref{app:traces}). New problems are sampled at every training step. \method{} and the language models are trained on identical streams of shortest demonstrated solutions, so that a model that imitates these solutions exactly is optimal at the trained lengths.

\emph{FSA deduction} is a layered system of rules that simulates a finite-state automaton. The actions are the rule sentences of the prompt, and executing a rule appends its conclusion. The shortest proof through $L$ layers consists of $2L{-}1$ applications of rules. Training uses 6 to 10 layers, whereas the longer test problems use 11 to 16 layers, and each problem lists 40 to 80 rules. \emph{iGSM} consists of arithmetic problems with dependent quantities after \citet{igsm2025}. A problem states some quantities directly, defines others through arithmetic on earlier quantities with values modulo 23, and asks for one of them. Each action computes one quantity that is currently computable. Since the necessary computations form a DAG, every order that respects the dependencies solves the problem. Training uses 3 to 9 necessary steps on graphs of 6 to 12 variables. The main test problems are drawn from the same distribution, while a band of longer problems uses 10 to 15 steps on graphs of 20 to 32 variables.

The two environments differ in how much an action sentence reveals about its consequence. In FSA, a rule already states its own conclusion, so that the difficulty lies in the selection of the rules. In iGSM, in contrast, the consequence is a computed value that the action sentence does not contain, so that the prediction is difficult as well.

\paragraph{Models and baselines}
\method{} is trained in four sizes, which we name 10M, 20M, 50M and 90M, and Table~\ref{tab:arch} lists the measured numbers of parameters. As the main baseline, we train decoder-only language models in the style of GPT with learned absolute position embeddings and 5M, 20M, 50M and 90M parameters, which minimize the next-token cross-entropy on the executed trajectories. As a policy, such a language model executes the candidate step with the highest log-likelihood per token. The training trajectories are the same for both model families, whereas the losses of \method{} additionally use the alternative steps that the environment executes during training.

Since longer problems may require more sequential computation, we further train two looped language models, which either share the weights of the whole stack \citep{dehghani2018universal} or feed the input again into every iteration \citep{geiping2025recurrent}. In addition, we train a sentence-level language model after \citet{lcm2024}, which pools every sentence into one latent vector and predicts the next vector autoregressively.

Another group of baselines adds a planning cost to the trained language model, with its weights frozen. The \emph{energy head of \method{} on a frozen language model} is the ranking head of \method{}, trained on the same ranking pairs but with the hidden states of the language model as input, so that it transfers the planning objective of \method{} to the representation of a language model. The \emph{state-value head on a frozen language model} estimates the number of remaining steps from the hidden state. To plan at depth $d$, both append $d$ candidate steps to the history, and in one variant of the state-value head the true consequences of these steps are appended as well. We also evaluate lookahead by likelihood, in which the language model scores continuations of several steps by their summed log-likelihood, following RAP and tree of thoughts \citep{hao2023rap,yao2023tot}. Furthermore, we evaluate a semantic world model \citep{berg2025swm}, which predicts whether the goal holds after a sequence of candidate steps.

Finally, two simple policies serve as reference points, of which the \emph{random} policy samples uniformly among the feasible actions, while the \emph{first-feasible} policy executes the first feasible step in the listed order. Appendix~\ref{app:protocol} describes all models in more detail.

\paragraph{Evaluation}\label{sec:eval}
Every policy selects one entry from a shuffled list of feasible actions. We use the term \emph{depth} for the number of steps that a planner imagines without observing their consequences. Since every policy eventually solves a problem when the number of steps is not limited tightly, we report the accuracy at budget $b$, which is the fraction of all test problems that a policy solves within $b$ times the necessary number of steps. Accuracy at $b=1$ therefore counts only shortest solutions. Appendix~\ref{app:overshoot} additionally reports the \emph{overshoot}, which is the number of executed actions divided by the necessary number on solved problems. Unless Appendix~\ref{app:complete} states a smaller number, we report the mean and the standard deviation over at least three training seeds with 100 test problems each.

\section{Results}
\label{sec:results}

\subsection{Comparison with language models}
Figure~\ref{fig:acclen} and Table~\ref{tab:fsa} compare \method{} with the language models on FSA. On problems that are longer than any problem seen in training, none of the language models that choose steps by likelihood finds a shortest solution, and within 1.25 times the shortest length the 50M model solves 12 percent of the problems, whereas the 20M and 90M models solve none. Looped language models likewise solve none of these problems within this budget. With the TD head, \method{} solves all longer problems within 1.25 times the shortest length, and it finds a shortest solution for about half of them. The language models need about twice the shortest length before they solve most of the longer problems (Figure~\ref{fig:acclen}). At the trained lengths, every language model and \method{} solve all problems within 1.25 times the shortest length, and the language models find a shortest solution for every problem.

When \method{} uses the contrastive ranking head in place of the TD head, it usually executes one or two additional steps, and the 10M model with this head solves 98 percent of the longer problems within 1.25 times the shortest length (Table~\ref{tab:sizes} in Appendix~\ref{app:complete}, which also reports larger models).

The energy head of \method{} can also be trained on the hidden states of a frozen language model, which then reads each candidate step in context. With one appended step, this combination solves all longer problems within 1.25 times the shortest length and finds a shortest solution for 80 percent of them. The planning objective of \method{} therefore also improves step selection when it is applied to the representation of a language model, although the likelihood of the same model solves few of these problems. With deeper lookahead this combination loses accuracy, however (Section~\ref{sec:lookahead}).

Since \method{} is also trained on the alternative steps that the environment executes, we train a language model on serialized trajectories that include these steps. It solves none of the longer problems within 1.25 times the shortest length (Table~\ref{tab:baselines}), so that the additional data alone does not explain the difference. Figure~\ref{fig:flops} in Appendix~\ref{app:complete} additionally compares all models at an equal number of floating-point operations.

\begin{table}[t]
\caption{Accuracy on FSA within $b$ times the shortest number of steps, as mean $\pm$ standard deviation over seeds. Longer problems have 11 to 16 layers, and problems of the trained lengths have 6 to 10 layers. The energy head on the frozen language model looks one step ahead, and the TD head of \method{} uses two imagined steps. The row of the looped language model pools shared and injected recurrence. Bold values mark the highest accuracy in a column when it is not shared by several models.}
\label{tab:fsa}
\centering\small
\setlength{\tabcolsep}{5pt}
\begin{tabular}{@{}lcccc@{}}
\toprule
 & \multicolumn{3}{c}{Longer problems} & Trained lengths \\
\cmidrule(lr){2-4}\cmidrule(l){5-5}
Model & $b{=}1$ & $b{=}1.1$ & $b{=}1.25$ & $b{=}1.25$ \\
\midrule
\multicolumn{5}{@{}l}{\emph{Language models}} \\
Language model, 20M & $.00$ & $.00$ & $.00$ & $1.00$ \\
Language model, 50M & $.00$ & $.00$ & $.12{\pm}.06$ & $1.00$ \\
Language model, 90M & $.00$ & $.00$ & $.00$ & $1.00$ \\
Looped language model & $.00$ & $.00$ & $.00$ & $1.00$ \\
\midrule
\multicolumn{5}{@{}l}{\emph{Energy head of \method{} on a frozen language model}} \\
Frozen language model, one appended step & $\mathbf{.80{\pm}.20}$ & $\mathbf{.98{\pm}.02}$ & $1.00$ & $1.00$ \\
\midrule
\multicolumn{5}{@{}l}{\emph{\method{}}} \\
TD head, 10M & $.51{\pm}.03$ & $.87{\pm}.09$ & $1.00$ & $1.00$ \\
\bottomrule
\end{tabular}
\end{table}

\subsection{Energy heads and lookahead}
\label{sec:lookahead}
Table~\ref{tab:depth} varies the number of imagined steps on the longer FSA problems. With the TD head, \method{} solves every problem within 1.25 times the shortest length at every depth and finds a shortest solution for 42 to 51 percent of them. The ranking head benefits from lookahead, since its accuracy within 1.25 times the shortest length increases from $.67$ at one imagined step to $1.00$ at two, and its accuracy within 1.1 times this length from $.17$ at one step to $.72$ at eight steps.

For the baselines on language models, the accuracy does not increase with depth. A language model that chooses the most likely step solves about one in eight of the longer problems, and when it searches over its own continuations for up to eight steps and selects the most likely one, it solves at most this fraction. The energy head of \method{} on a frozen language model solves all problems at one step and none at eight steps, because the language model does not predict future states, so that at larger depths the scores of the head hardly differ between the candidates. The accuracy is therefore preserved at larger depths only for \method{}, in which a trained predictor advances the latent state.

The second part of Table~\ref{tab:depth} repeats this comparison on iGSM problems with 17 to 24 necessary operations, which are larger than every problem seen in training. Every method imagines only feasible continuations here, and we report the overshoot, the number of executed steps divided by the necessary number. The overshoot of \method{} with the TD head decreases steadily as the search looks further ahead, whereas a value head on a frozen language model does not improve with depth, and planning by goal distance improves up to four imagined steps.

\begin{table}[t]
\caption{Planning by the number of imagined steps. The upper part gives the accuracy on longer FSA problems within 1.25 times the shortest number of steps, with the 10M encoder of \method{}. Lookahead by likelihood at eight steps was evaluated on 10 problems per seed. The lower part gives the overshoot on iGSM problems with 17 to 24 necessary operations, for which $1.00$ is optimal.}
\label{tab:depth}
\centering\small
\setlength{\tabcolsep}{4pt}
\begin{tabular}{@{}l*{4}{>{\centering\arraybackslash}p{1.45cm}}@{}}
\toprule
 & \multicolumn{4}{c}{Imagined steps} \\
\cmidrule(l){2-5}
Policy & 1 & 2 & 4 & 8 \\
\midrule
\multicolumn{5}{@{}l}{\emph{FSA, accuracy on longer problems, higher is better}} \\
Language model, likelihood lookahead & $.12{\pm}.04$ & $.09{\pm}.07$ & $.10{\pm}.07$ & $.03{\pm}.06$ \\
State-value head on frozen language model & $.07{\pm}.12$ & $.00$ & $.00$ & $.00$ \\
\quad with true consequences appended & $.01{\pm}.02$ & $.00$ & $.00$ & $.00$ \\
Energy head of \method{} on frozen language model & $\mathbf{1.00}$ & $.32{\pm}.49$ & $.01{\pm}.01$ & $.00$ \\
Semantic world model & $.00$ & $.00$ & $.00$ & $.00$ \\
\addlinespace[2pt]
\method{}, ranking head & $.67{\pm}.34$ & $\mathbf{1.00}$ & $\mathbf{1.00}$ & $\mathbf{1.00}$ \\
\method{}, TD head & $\mathbf{1.00}$ & $\mathbf{1.00}$ & $\mathbf{1.00}$ & $\mathbf{1.00}$ \\
\midrule
\multicolumn{5}{@{}l}{\emph{iGSM, overshoot on problems with 17 to 24 operations, lower is better}} \\
Value head on frozen language model & $2.07{\pm}.04$ & $2.08{\pm}.04$ & $2.09{\pm}.05$ & $2.09$ \\
\method{}, goal distance & $2.12{\pm}.01$ & $1.96{\pm}.11$ & $1.88{\pm}.14$ & $1.96{\pm}.07$ \\
\method{}, TD head & $\mathbf{2.01{\pm}.03}$ & $\mathbf{1.85{\pm}.07}$ & $\mathbf{1.81{\pm}.05}$ & $\mathbf{1.78{\pm}.10}$ \\
\bottomrule
\end{tabular}
\end{table}

\subsection{Planning by goal distance and the learned representation}
To examine whether the latent space itself contains information that is useful for planning, we remove the energy head and plan with the distance to the goal embedding and one imagined step. Table~\ref{tab:gd} shows on iGSM that this planner finds a shortest solution more often than a random policy, than an untrained encoder and than both ablations of the training objective. Within 1.5 times the shortest length, the planner solves about half of the problems, while these other policies solve about a third. Distances in the trained latent space are therefore informative about progress toward the goal.

The same table shows that both terms of the training objective in Equation~\ref{eq:lejepa} are necessary. When either term is removed, goal-distance planning solves no more problems than with the untrained encoder. Without SIGReg, the encoder collapses to a nearly constant embedding. Without the prediction term, the embeddings remain distinct, although an imagined state is then rarely closest to the encoding of the true successor. On the longer FSA problems, the state imagined by \method{} is closest to the true successor for more than nine in ten states up to four steps and for about three in four after eight, whereas the ablations stay near the chance level of one in four (Appendix~\ref{sec:wmprobes}).

\begin{table}[t]
\caption{Accuracy of planning by goal distance on iGSM at the trained lengths within $b$ times the shortest number of steps, and the fraction of states in longer FSA problems for which the state imagined after $k$ steps is closer to the encoding of the true successor than to the encodings of the three alternative successors. Reference policies are listed in Table~\ref{tab:gd-full}.}
\label{tab:gd}
\centering\small
\setlength{\tabcolsep}{4pt}
\begin{tabular}{@{}lcccccc@{}}
\toprule
 & \multicolumn{2}{c}{iGSM, goal distance} & \multicolumn{4}{c}{FSA, true successor closest} \\
\cmidrule(lr){2-3}\cmidrule(l){4-7}
Model & $b{=}1$ & $b{=}1.5$ & $k{=}1$ & $k{=}2$ & $k{=}4$ & $k{=}8$ \\
\midrule
Random policy or chance & $.09$ & $.36$ & $.25$ & $.25$ & $.25$ & $.25$ \\
Untrained encoder & $.11$ & $.38$ & $.43$ & $.42$ & $.31$ & $.39$ \\
\method{} without SIGReg & $.10{\pm}.04$ & $.35{\pm}.01$ & $.35$ & $.42$ & $.38$ & $.36$ \\
\method{} without prediction & $.09{\pm}.03$ & $.37{\pm}.04$ & $.34$ & $.40$ & $.37$ & $.32$ \\
\method{} & $\mathbf{.17{\pm}.04}$ & $\mathbf{.52{\pm}.08}$ & $\mathbf{.95}$ & $\mathbf{.95}$ & $\mathbf{.93}$ & $\mathbf{.76}$ \\
\bottomrule
\end{tabular}
\end{table}

Two policies that do not plan by goal distance solve more iGSM problems of the trained size (Table~\ref{tab:gd-full}). A policy that always executes the first feasible computation solves $.55$ of them within 1.5 times the shortest length, because the generator lists the computations in a favourable order, and language models that learn from gold solutions which computation comes next solve $.89$. On iGSM problems with 10 to 15 steps, all policies solve at most 13 percent of the problems within this budget, and goal distance alone also rarely solves a longer FSA problem within it. The distance is thus too coarse for efficient plans on long problems, which motivates the use of energy heads.

The quality of the representation affects how well the TD head plans. A TD head trained afterwards on a frozen encoder and predictor that were trained only with prediction and SIGReg solves $.78{\pm}.10$ of the longer problems at a budget of 1.25, compared with $1.00$ for the jointly trained head, whereas on an encoder and predictor frozen at random initialization it solves only $.05$. The constraints from hindsight and from exchanged goals in Equation~\ref{eq:rank} are also necessary, since heads trained by bootstrapping alone on an earlier world model plan at the level of the random policy (Appendix~\ref{app:complete}).

Finally, Table~\ref{tab:ablations} varies single components of the ranking head, which solves none of the longer problems without hindsight ranking, with a quasimetric parametrization, or without joint training.

\section{Conclusion}
\label{sec:conclusion}

We introduced Language-Reasoning JEPA, an action-conditioned world model over sentences with a jointly trained energy head, which selects each reasoning step by comparing the imagined consequences of candidate steps in latent space. \method{} solves every deduction problem with few additional steps, even on chains longer than any seen in training, whereas token-level language models solve only a small fraction of them within the same budget. Its accuracy is preserved when the search looks several steps ahead, while it declines for a state-value head and for the same energy head when they are trained on a frozen language model. Without the energy head, a planner that minimizes the distance to the embedding of the solved problem still solves more arithmetic problems than a random policy and an untrained network, although language models trained on gold solutions remain better. These results indicate that planning with a latent world model, which has mainly been studied for images and robots, also applies to reasoning in language.

\section*{Limitations and Future Work}
\label{sec:limitations}

The environments in this study were chosen so that the effect of latent planning can be measured exactly. They are therefore synthetic and deterministic, every policy receives the set of admissible actions, and an oracle executor computes the consequences of every step, including the counterfactual ones that are used in training. The goal-distance planner additionally receives the solved problem state as a goal observation, similar to a goal image in robotics.

These restrictions concern components outside the world model and can be relaxed without changing the planner. For example, a language model could propose candidate steps in free text, which \method{} would rank by their imagined consequences, and Appendix~\ref{app:nlpoc} contains a first test on web text without any symbolic environment. Moreover, a goal could be given as a sentence that describes the target state, and counterfactual consequences could be collected from the policy's own rollouts.

Since prediction alone does not determine latent distances (Proposition~\ref{prop:ambiguity}), a further direction is an objective under which distances reflect the number of remaining steps. A hierarchical JEPA \citep{lecun2022path} that plans over sentences and paragraphs would extend the search to longer open-ended texts.

\section*{AI Use Statement}
In this work we used generative AI tools for writing and debugging the data generators, the training
and evaluation scripts and the analysis code, for tabulating results, and
for editing the text of the manuscript under the direction of
the authors. We also used them to check the bibliography, and every entry
was subsequently verified against its source by the authors. We have not used
generative AI tools for generating research ideas, and no model-written
text or code enters the training data. All AI-assisted code was reviewed and
tested by the authors, every number in the paper was checked against the
evaluation outputs, and all text was reviewed and revised by the authors.
We take responsibility for the final content of this work, including text,
claims and artifacts produced with the aid of generative AI.

\section*{Reproducibility Statement}
Appendix~\ref{app:protocol} describes every architecture, the weights of all training objectives, the parameters of the generators and the evaluation protocol. In addition, Appendix~\ref{app:complete} reports all results in detail, and Appendix~\ref{app:repro} describes the released software. The code is available at \url{https://github.com/Thiggel/lr-jepa}, and the trained checkpoints are available at \url{https://huggingface.co/flaitenberger/lr-jepa}.

\section*{Acknowledgments}
The authors gratefully acknowledge the scientific support and HPC resources provided by the Erlangen National High Performance Computing Center (NHR@FAU) of the Friedrich-Alexander-Universit\"at Erlangen-N\"urnberg (FAU) under the NHR project c107fa. NHR funding is provided by federal and Bavarian state authorities. NHR@FAU hardware is partially funded by the German Research Foundation (DFG) -- 440719683. The authors gratefully acknowledge the computing time granted by the Resource Allocation Board and provided on the supercomputer Emmy/Grete at NHR-Nord@G\"ottingen and on the supercomputer Lise at NHR@ZIB as part of the NHR infrastructure. The calculations for this research were conducted with computing resources under the project bem00089. The authors also gratefully acknowledge the computing time provided on the high-performance computer CLAIX at RWTH Aachen University under the project p0029271.

\bibliography{references}
\bibliographystyle{iclr2027_conference}

\appendix
\section{Proofs}
\label{app:proofs}

This appendix proves the statements of Section~\ref{sec:approach}. It first shows that predictively equivalent histories have equal values under every policy, and it then proves the two propositions of the main text.

\paragraph{Setting}
Throughout, $\mathcal{M}$ is the partially observed decision process of Section~\ref{sec:framework}. A policy $\pi$ maps histories to distributions over actions, and $\pi$ is called \emph{admissible} at $h$ if it assigns positive probability only to feasible actions along every trajectory that it induces from $h$. For a horizon $\tau\le\infty$, let $W_{h,\pi}=(Y_{t+1:\tau},C_{t:\tau},A_{t:\tau})$ denote the random future sequence of observations, costs and feasible sets that results from following $\pi$ from $h$. This sequence takes values in the canonical sequence space with its product $\sigma$-algebra.

\begin{proposition}[Value sufficiency]
\label{prop:sufficiency}
Assume the per-step cost and the termination event are measurable functions of $(Y,C,A)$. If $h\sim_{\mathrm{pred}}h'$, then the admissible policy sets at $h$ and $h'$ coincide, $V^\pi(h)=V^\pi(h')$ for every admissible policy $\pi$, and therefore $V^\star(h)=V^\star(h')$.
\end{proposition}

\begin{proof}[Proof of Proposition~\ref{prop:sufficiency}]
We first show that the admissible policy sets coincide. The feasibility processes $A_{t:\tau}$ have the same law under every policy by Equation~\ref{eq:predictive-equivalence}. In particular, the feasible set at the root, $A_t$, is almost surely equal under $h$ and $h'$. By recursion, the feasible sets at all reachable later histories agree as well, so that a policy is admissible at $h$ if and only if it is admissible at $h'$.

Now fix an admissible policy $\pi$. By assumption, the return $G=\sum_{k\ge t}\mathbf{1}\{\text{not terminated before }k\}\,c_k$ is a measurable function $g(W_{h,\pi})$ of the future sequence, since the per-step cost and the termination event are measurable functions of $(Y,C,A)$. Equation~\ref{eq:predictive-equivalence} states that $W_{h,\pi}\overset{d}{=}W_{h',\pi}$. Since measurable functions of random elements with equal distribution are equal in distribution, it follows that $g(W_{h,\pi})\overset{d}{=}g(W_{h',\pi})$, and taking expectations yields
\[
V^\pi(h)=\mathbb{E}[g(W_{h,\pi})]=\mathbb{E}[g(W_{h',\pi})]=V^\pi(h').
\]
The expectations exist because $G$ is bounded in the deterministic environments with finite horizon that this paper considers, whereas in the general case integrability has to be assumed. Because the two admissible sets coincide and $V^\pi$ takes the same value at $h$ and $h'$ for every policy in them, we obtain
\[
V^\star(h)=\sup_\pi V^\pi(h)=\sup_\pi V^\pi(h')=V^\star(h'). \qedhere
\]
\end{proof}

\begin{proof}[Proof of Proposition~\ref{prop:ambiguity}]
For the first claim, let $z=E(h)$ be a realized state and let $a$ be feasible at $h$. Then
\[
\widetilde P(\widetilde E(h),z_a)=\widetilde P(b(E(h)),z_a)=b(P(E(h),z_a))=b(E(T(h,a)))=\widetilde E(T(h,a)),
\]
so that every realized transition is reproduced exactly. Moreover, the predictor $\widetilde P$ is well defined on the realized pairs because $b$ is injective on $Z$.

For the second claim, let $z_+,z_-,z_g\in Z$ be distinct with $\|z_+-z_g\|<\|z_--z_g\|$. Define $b$ on $Z$ by exchanging $z_+$ and $z_-$ and fixing every other point, so that $b(z_+)=z_-$, $b(z_-)=z_+$ and $b(z)=z$ for all other states. This map is a bijection of $Z$ onto itself and hence an injection into $\mathbb{R}^{d_z}$. It satisfies
\[
\|b(z_+)-b(z_g)\|=\|z_--z_g\|>\|z_+-z_g\|=\|b(z_-)-b(z_g)\|,
\]
which reverses the order of the goal distances, while every realized transition remains intact by the first claim. Consequently, no loss that evaluates the prediction of transitions on realized data distinguishes $(E,P)$ from $(\widetilde E,\widetilde P)$, and the order of the goal distances is therefore not identified by the prediction of transitions.
\end{proof}

\begin{proof}[Proof of Proposition~\ref{prop:ordering}]
Let $\sigma$ be the learned score, and consider greedy selection $a_t\in\arg\max_a\sigma(h_t,a)$. We prove by induction on $d=D^\star(h)$ that from any history $h$ reachable from $h_0$ by optimal actions, greedy selection reaches the goal in exactly $d$ actions.

In the base case $d=0$, the history is terminal and no action is needed. For the inductive step, let $D^\star(h)=d>0$. Since $D^\star(h_0)$ is finite and the problem is deterministic with unit costs, the set of optimal actions at $h$ is nonempty. By hypothesis, the score of every optimal action at $h$ is strictly higher than the score of every suboptimal action. Greedy selection therefore executes an optimal action $a$, for which $D^\star(T(h,a))=d-1$. The successor $T(h,a)$ is again reachable from $h_0$ by optimal actions, so that the ranking hypothesis applies to it as well. By the inductive hypothesis, greedy selection reaches the goal from $T(h,a)$ in exactly $d-1$ further actions, which gives a total of $d$ actions.

For the second part, let $\sigma^\star$ be a score with minimal gap $\Delta>0$ between every optimal and every suboptimal action at every history covered by the hypothesis, and let $\widehat\sigma$ satisfy $|\widehat\sigma(h,a)-\sigma^\star(h,a)|<\Delta/2$ for all such $(h,a)$. For an optimal action $a^+$ and a suboptimal action $a^-$ at the same history, it holds that
\[
\widehat\sigma(h,a^+)>\sigma^\star(h,a^+)-\tfrac{\Delta}{2}\ge\sigma^\star(h,a^-)+\Delta-\tfrac{\Delta}{2}>\widehat\sigma(h,a^-),
\]
so that $\widehat\sigma$ also satisfies the hypothesis of a strict ranking, and the first part of the proof applies.
\end{proof}

\section{Protocol details}
\label{app:protocol}

This appendix describes the models, the training, the environments and the evaluation in the detail that is needed to repeat the experiments. Two versions of the world model of \method{} appear in the paper. The results with the goal distance and with the TD head use the world model of Section~\ref{sec:backbone}, which is trained only with latent prediction and SIGReg and which encodes its targets with the online encoder. The results with the ranking head use an earlier version, in which an exponential moving average (EMA) of the encoder provides the targets and several auxiliary losses are added.

\begin{algorithm}[t]
\caption{Beam search with an energy head for the choice of one executed action. The encoder is denoted by $E$, the predictor by $P$ and the energy head by $F_\psi$.}
\label{alg:plan}
\begin{algorithmic}[1]
\STATE $z\leftarrow E(h)$;\quad $M\leftarrow$ feasible actions at $h$;\quad $B\leftarrow\{(z,\,[\,],\,0)\}$
\FOR{$\ell=1$ to $d$}
  \STATE $B'\leftarrow\emptyset$
  \FORALL{$(z',p,s)\in B$, candidate $a\in M$ not in $p$}
     \STATE $\widehat z\leftarrow P(z',z_a)$;\quad $s'\leftarrow s+F_\psi(z,\widehat z,z_g,\ell)$
     \STATE add $(\widehat z,\,p{+}[a],\,s')$ to $B'$
  \ENDFOR
  \STATE $B\leftarrow$ best elements of $B'$ by mean prefix energy $s'/\ell$, keeping 4 continuations per root candidate
\ENDFOR
\STATE execute first action of $\arg\min_{(\cdot,p,s)\in B} s$
\end{algorithmic}
\end{algorithm}

\paragraph{Architectures}
Table~\ref{tab:arch} lists all models of the paper. The names of the models contain nominal sizes, while the table states the measured numbers of trainable parameters. In the earlier world model, the EMA encoder doubles the number of stored parameters, but it is not trained. The looped language models use the width of the smallest language model and one Transformer block that is applied repeatedly. The variant that feeds the input into every iteration is trained with a random number of iterations, which has a mean of 8 and a maximum of 32, and with truncated backpropagation \citep{geiping2025recurrent}. All experiments with the TD head and all experiments on iGSM use the architecture of \method{} with 10M parameters, while the language models on iGSM have 5M parameters.

\begin{table}[h]
\caption{Architectures and numbers of trainable parameters of all models.}
\label{tab:arch}
\centering\small
\setlength{\tabcolsep}{6pt}
\begin{tabular}{@{}llll@{}}
\toprule
Model & Width & Layers & Parameters \\
\midrule
Language model, 5M & 256 & 6 & 4.8M \\
Language model, 20M & 384 & 8 & 15.9M \\
Language model, 50M & 512 & 16 & $\approx$50M \\
Language model, 90M & 768 & 13 & $\approx$92M \\
Looped language model, both variants & 256 & 1 shared & $\approx$1M per iteration \\
Sentence-level language model & 256 & 2 encoder, 4 state, 2 decoder & 7.3M \\
Looped sentence-level language model & 256 & 2 encoder, 1 shared state, 2 decoder & 5.7M \\
\midrule
\method{}, 10M & 128 & 4 encoder, 2 predictor & 7.7M \\
\method{}, 20M & 384 & 5 encoder, 3 predictor & 19.8M \\
\method{}, 50M & 512 & 11 encoder, 5 predictor & 59.7M \\
\method{}, 90M & 768 & 9 encoder, 4 predictor & 111.1M \\
\bottomrule
\end{tabular}
\end{table}

\paragraph{World model with latent prediction and SIGReg}
The world model of Section~\ref{sec:backbone} is trained with Equation~\ref{eq:lejepa} and no other loss. The smooth-$\ell_1$ loss compares the predicted consequences of executed and counterfactual actions with the encodings of the observed consequences by the same encoder. SIGReg uses the Epps-Pulley statistic with $\lambda=1$ and 256 random projections. The models with 10M parameters are trained for 3000 steps on FSA and for 12{,}500 steps on iGSM, whereas the ablations without SIGReg or without the prediction loss are trained for 1600 steps. The TD head adds Equation~\ref{eq:td} with $\kappa=0.9$ and $\gamma=0.98$, together with the ranking losses over $\mathcal{C}_{\mathrm{hind}}$ and $\mathcal{C}_{\mathrm{swap}}$ with a weight of one.

\paragraph{Training}
All models are trained from scratch on newly sampled problems, so that no problem is repeated. The models are optimized with AdamW in bf16 precision without dropout, with a learning rate of $10^{-4}$ for \method{} and of $3\times10^{-4}$ for the language models unless stated otherwise. The earlier world model is trained for a fixed time, which is 2{,}200 seconds for the models with 10M parameters and 1 to 2 hours for the larger ones, and the momentum of its EMA encoder increases from $0.99$ to $0.999$. The language models are trained with cross-entropy on the solution tokens of the same executed trajectories and receive a matched training time, which is 1{,}900 seconds for the smallest size and equals the time of the corresponding \method{} model for the larger sizes. The released checkpoints and configurations state the resulting numbers of optimizer steps. The tokenizer splits the text at whitespace into words and has two special tokens for padding and unknown words, while the period tokens mark the ends of the sentences. To train \method{} on every step of a demonstration, all positions of a trajectory are placed in consecutive rows of a batch, where each trajectory provides 19 positions and the batch size is 38. Every position therefore receives supervision from counterfactual actions and from imagined sequences.

\paragraph{Losses of the earlier world model}
The ranking losses in Equation~\ref{eq:rank} are pairwise logistic losses on energy differences with a margin of $0.5$ and a temperature of $0.3$. The weight of the feasibility ranking is $4.0$, whereas all other losses have a weight of $1.0$. These other losses comprise
\begin{itemize}[leftmargin=1.4em,itemsep=1pt,topsep=2pt]
\item the smooth-$\ell_1$ prediction of the latent consequences of executed and counterfactual actions,
\item the hindsight ranking with horizons up to the full remaining length,
\item the goal-swap ranking,
\item the horizon ranking, which compares imagined states at the horizons 1, 2, 4 and 8,
\item the regularizer VICReg with a variance target of $1.0$ and a covariance weight of $0.04$,
\item an auxiliary language-model head that predicts the next sentence,
\item a decoder that reconstructs the action, and
\item a reconstruction of the counterfactual states.
\end{itemize}
At each of the 19 positions of a trajectory, there are 26 candidate actions, of which 2 are feasible, 16 are infeasible and 8 are redundant, and up to 8 of them are followed by a counterfactual rollout. Consequently, \method{} observes roughly ten times as many executed transitions as the language models, which are trained on one path per problem. The released configurations contain the exact numbers for every model.

\paragraph{FSA problems}
The FSA deduction problems simulate a finite-state automaton with implications between facts about attributes, which are organized in layers. Each layer introduces rules with four alternatives and two additional facts per step, so that a problem lists 40 to 80 rules in total. A rule is feasible if it has not been applied yet and if all of its antecedents have been derived.

\paragraph{Planner}
The planner of Equation~\ref{eq:gd} uses iCEM with a population of 128 admissible sequences and three iterations. With the goal distance as cost, the horizon is one unless stated otherwise. With the TD head, the same search is performed at depth $d$ with the mean energy of the imagined states as cost (Section~\ref{sec:energyhead}). The ranking head on the earlier world model uses the beam search of Algorithm~\ref{alg:plan}. This search expands every admissible first action, up to a maximum of 64, and keeps the four best continuations of every first action at each level, so that no first action is discarded before the final depth is reached. The sequences are compared by their mean energy. We chose the parameters of iCEM and of the beam search once before the evaluation and did not tune them. At every level of the beam, the energy is computed relative to the current state, and the level $\ell$ serves as the horizon input. The training covers these inputs, since it uses all positions of a trajectory with horizons up to the full remaining length.

The comparison of search depths on iGSM (lower part of Table~\ref{tab:depth}) uses a different search. At depths greater than one, the planner samples up to 256 random sequences of feasible actions, which contain every feasible first action at least once, and shortens them to the length of the shortest one. The score of every imagined state is standardized across the sequences at the same depth. The cost of a sequence is the standardized score after its first action plus a weighted mean of the scores at the later depths, where the weight decreases by a factor of $0.8$ per step. The planner executes the first action of the sequence with the lowest cost. This rule applies to the TD head and to the goal distance, and we selected it among several variants on problems of the same evaluation set.

The energy head is trained with goals that are encodings of states observed later in a demonstration, whereas at test time the goal input is the encoding of the context, in which the prompt states the goal. This difference is small at the end of a trajectory, because the last observed states approach the terminal state that the context describes. Moreover, the goal-swap ranking relates the two kinds of goals to each other, although its removal changes the results by less than one standard deviation (Table~\ref{tab:ablations}). The world models and the token-level language models use learned absolute position embeddings, except for the models in Table~\ref{tab:rotary}.

\paragraph{Evaluation}
The evaluation problems are generated with seeds that are not used for training, and the lists of candidate steps are shuffled. An episode ends when the goal is reached or when four times the necessary number of steps has been executed. The accuracy at budget $b$ is computed over all episodes and counts an episode as solved if it reaches the goal within $b$ times the necessary number of steps, while the overshoot is computed over the solved episodes. A standard deviation of $0.00$ in a table means that the results of all seeds agree at the reported precision. When a language model generates its solution freely, it decodes without interruption up to a number of tokens that corresponds to four times the necessary steps. The generated text is then split into sentences, which are checked symbolically. Such an episode is solved if every generated sentence is a rule of the prompt or the true consequence of the previous rule and if the goal is derived.

\paragraph{Sentence-level language model}
The sentence-level language model consists of three parts. An encoder with two layers maps every sentence, which is either a sentence of the prompt, a step or a consequence, to one latent vector. A causal model with four layers then processes the sequence of these vectors. Finally, a decoder with two layers attends to the current latent state and is trained with cross-entropy to generate the sentence of the next step. When the model is used as a policy, it scores each candidate step with the log-likelihood of the decoder normalized by the length of the sentence, as the language model on tokens does. The looped variant applies one shared block repeatedly in place of the four layers and is evaluated with 1 to 16 iterations.

\paragraph{Computational cost}
We count $2N$ floating-point operations (FLOPs) for a module with $N$ parameters that processes one position. For \method{}, the evaluation records the number of token positions that the encoder processes and the number of evaluations of the predictor and the energy head in every episode, so that the cost of all modules is included. For the language models, the number of token positions follows from the scoring of the candidate steps and the measured length of the episodes, and for the looped language models it is multiplied by the number of iterations. For the sentence-level language models, we count the encoder on the tokens of the two sentences that are added per step, the causal model on all latent vectors that are present at that step, and the decoder on the tokens of all candidate steps (\texttt{figures/make\_sentence\_lm\_flops.py}).

\FloatBarrier
\section{Complete results}
\label{app:complete}

This appendix reports the results that the main text summarizes, together with additional experiments. Unless stated otherwise, every number is the accuracy at budget $b$, which is the fraction of problems that a policy solves within $b$ times the shortest number of steps (Section~\ref{sec:eval}). Some experiments are reported by their mean overshoot, which is the number of executed steps divided by the necessary number, because only this quantity was recorded for them. A lower overshoot is better, and a random policy has an overshoot of about $2.0$.

\paragraph{Number of test problems}
The results in Table~\ref{tab:gd}, in Table~\ref{tab:depth}, for the language models and for the ablations in Table~\ref{tab:ablations} use 100 test problems per seed. The looped language models, the ranking head with 20M and 90M parameters and the lookahead by likelihood at eight steps are evaluated on 10 problems per seed, because a deep search over more problems exceeded the available computing time. The rows of \method{} with the ranking head in Table~\ref{tab:depth} come from a second set of three training runs of the 10M model with the same configuration, for which all four depths were evaluated, so that their accuracy at four imagined steps differs slightly from the value in Table~\ref{tab:fsa}. For the same reason, some of the experiments on model size and learning rate below use 10 problems per seed, which we state in each case.

\paragraph{Search depth and model size}
Table~\ref{tab:sizes} reports \method{} with the ranking head at every model size and four imagined steps, in the format of Table~\ref{tab:fsa}. The 10M and 50M models solve almost all longer problems within 1.25 times the shortest length, whereas the 20M and 90M models vary strongly between seeds and the 90M model solves fewer than half of the problems at the trained lengths within this budget.

\begin{table}[h]
\caption{Accuracy of \method{} with the ranking head and four imagined steps on FSA within $b$ times the shortest number of steps, by model size, as mean $\pm$ standard deviation over three seeds. The 10M and 50M models are evaluated on 100 problems per seed and the 20M and 90M models on 10 problems per seed.}
\label{tab:sizes}
\centering\small
\setlength{\tabcolsep}{5pt}
\begin{tabular}{@{}lccccc@{}}
\toprule
 & \multicolumn{2}{c}{Trained lengths} & \multicolumn{3}{c}{Longer problems} \\
\cmidrule(lr){2-3}\cmidrule(l){4-6}
Model & $b{=}1$ & $b{=}1.25$ & $b{=}1$ & $b{=}1.1$ & $b{=}1.25$ \\
\midrule
\method{}, ranking head, 10M & $.00$ & $\mathbf{1.00}$ & $.00$ & $\mathbf{.74{\pm}.26}$ & $\mathbf{.98{\pm}.04}$ \\
\method{}, ranking head, 20M & $.00$ & $\mathbf{1.00}$ & $.00$ & $.60{\pm}.36$ & $.70{\pm}.36$ \\
\method{}, ranking head, 50M & $.00$ & $.94{\pm}.10$ & $.00$ & $.61{\pm}.36$ & $.94{\pm}.09$ \\
\method{}, ranking head, 90M & $.00$ & $.47{\pm}.42$ & $.00$ & $.17{\pm}.21$ & $.37{\pm}.47$ \\
\bottomrule
\end{tabular}
\end{table}

Table~\ref{tab:depthgrid} varies the number of imagined steps for every size of \method{} with the ranking head on the longer FSA problems. The models with 10M and 50M parameters improve with depth and solve almost every problem within 1.25 times the shortest length from four imagined steps on. The 20M model improves as well, although it remains at a lower accuracy. The 90M model, in contrast, becomes worse with depth when it is trained with a learning rate of $10^{-4}$, whereas its results vary strongly between seeds with a learning rate of $3\times10^{-5}$.

The last two rows contain models of other widths. A model of width 256 that is trained on all positions of each trajectory, as the 10M model is, shows the same trend at a lower accuracy, while a model of width 512 changes little with depth. Two further variants, for which only the overshoot was recorded, become slightly worse with depth. One of them is trained on randomly drawn positions with a larger batch and has an overshoot of $1.57$, $1.57$, $1.65$ and $1.66$ at one, two, four and eight imagined steps, and the other is trained with the longest imagined sequences. An improvement with depth therefore depends on how the model with the ranking head is trained.

\begin{table}[h]
\caption{Accuracy of \method{} with the ranking head on longer FSA problems within 1.25 times the shortest number of steps, by the number of imagined steps. The values are given as mean $\pm$ standard deviation over three seeds with 10 problems each.}
\label{tab:depthgrid}
\centering\small
\setlength{\tabcolsep}{6pt}
\begin{tabular}{@{}lcccc@{}}
\toprule
 & \multicolumn{4}{c}{Imagined steps} \\
\cmidrule(l){2-5}
Model & 1 & 2 & 4 & 8 \\
\midrule
10M & $.60{\pm}.53$ & $\mathbf{1.00}$ & $.97{\pm}.06$ & $.97{\pm}.06$ \\
20M & $.30{\pm}.44$ & $.50{\pm}.46$ & $.70{\pm}.36$ & $.77{\pm}.25$ \\
50M & $.77{\pm}.40$ & $.77{\pm}.40$ & $.97{\pm}.06$ & $.97{\pm}.06$ \\
90M, learning rate $10^{-4}$ & $.67{\pm}.25$ & $.47{\pm}.15$ & $.23{\pm}.23$ & $.17{\pm}.21$ \\
90M, learning rate $3{\times}10^{-5}$ & $.30{\pm}.26$ & $.27{\pm}.31$ & $.37{\pm}.47$ & $.43{\pm}.51$ \\
\midrule
Width 256, trained on all positions & $.08{\pm}.10$ & $.35{\pm}.23$ & $.65{\pm}.43$ & $.73{\pm}.38$ \\
Width 512 & $.60{\pm}.36$ & $.57{\pm}.40$ & $.67{\pm}.42$ & $.67{\pm}.42$ \\
\bottomrule
\end{tabular}
\end{table}

\paragraph{Overshoot by search depth}
We also trained three models with the ranking head and rotary position embeddings and recorded their overshoot on longer problems with 10 problems per seed (Table~\ref{tab:rotary}). The overshoot of the model of width 256 and of a 10M model that is trained four times longer decreases with depth, whereas that of the 20M model does not.

\begin{table}[h]
\caption{Mean overshoot of \method{} with the ranking head and rotary position embeddings on longer FSA problems, by the number of imagined steps. A lower overshoot is better.}
\label{tab:rotary}
\centering\small
\setlength{\tabcolsep}{6pt}
\begin{tabular}{@{}lcccc@{}}
\toprule
 & \multicolumn{4}{c}{Imagined steps} \\
\cmidrule(l){2-5}
Model & 1 & 2 & 4 & 8 \\
\midrule
Width 256, trained on all positions & $1.33$ & $1.28$ & $1.20$ & $1.19$ \\
20M & $1.33$ & $1.33$ & $1.35$ & $1.36$ \\
10M, trained four times longer & $1.25$ & $1.23$ & $1.19$ & $1.19$ \\
\bottomrule
\end{tabular}
\end{table}

\paragraph{Learning rates}
To test whether the language models are limited by their learning rate, we train the smallest one with learning rates of $3\times10^{-5}$, $10^{-4}$, $10^{-3}$ and $3\times10^{-3}$, with one training run and 10 test problems per setting. At every learning rate, the model solves all problems of the trained lengths with the shortest number of steps, while it solves none of the longer problems within 1.25 times the shortest length. The same holds at 90M parameters, where only one in ten longer problems is solved within 1.5 times the shortest length at a learning rate of $10^{-4}$.

For \method{} with 10M parameters and the ranking head, we likewise train one model per learning rate. With four imagined steps, it solves $.90$, $1.00$, $.40$ and $.90$ of the longer problems within 1.25 times the shortest length at learning rates of $3\times10^{-5}$, $3\times10^{-4}$, $10^{-3}$ and $3\times10^{-3}$, and with eight imagined steps it solves $.90$, $1.00$, $.40$ and $.70$. The learning rate of $10^{-4}$ that is used in the main text therefore lies within a range of rates with high accuracy.

\paragraph{Baselines on FSA}
Table~\ref{tab:baselines} reports the baselines that add a planning cost, additional data or a search to the language model. The energy head of \method{} on the frozen language model is a network with two layers. Its input is the concatenation of three hidden states of the language model, which are the state before the candidate step, the state after the candidate step has been read and the state of the prompt. It is trained with the counterfactual and feasibility pairs of Section~\ref{sec:approach} on the same positions of the trajectories. At one imagined step, it solves all problems within 1.25 times the shortest length. At larger depths, its input differs between the candidate sequences mainly in the sentence that was appended last, so that the scores hardly differ between the first steps and the accuracy decreases.

The state-value head predicts the number of remaining steps from the hidden state of the language model after the history and the imagined steps have been read. The planner of \method{} then minimizes this prediction at the end of the imagined sequence. In one variant, the true consequence is appended after every imagined step, so that the environment itself provides the simulation, although the results do not improve with depth in this case either.

The language model that is trained on serialized trajectories with alternative steps observes the same counterfactual consequences as \method{} in the form of text. Finally, the lookahead by likelihood appends each candidate rule together with its conclusion, computes the likelihood of the continuation and executes the first step of the most likely sequence. It considers four continuations per step and at most 64 sequences.

\begin{table}[h]
\caption{Accuracy of the baselines on FSA within $b$ times the shortest number of steps, by the number of imagined steps. The values are given as mean $\pm$ standard deviation over three seeds with 100 problems each, except for lookahead by likelihood at eight steps with 10 problems per seed. A random policy solves no longer problem at any of these budgets.}
\label{tab:baselines}
\centering\small
\setlength{\tabcolsep}{5pt}
\begin{tabular}{@{}lccccc@{}}
\toprule
 & & Trained lengths & \multicolumn{3}{c}{Longer problems} \\
\cmidrule(lr){3-3}\cmidrule(l){4-6}
Policy & Steps & $b{=}1.25$ & $b{=}1.1$ & $b{=}1.25$ & $b{=}1.5$ \\
\midrule
Energy head of \method{} on frozen language model & 1 & $\mathbf{1.00}$ & $\mathbf{.98{\pm}.02}$ & $\mathbf{1.00}$ & $\mathbf{1.00}$ \\
 & 2 & $.44{\pm}.48$ & $.21{\pm}.36$ & $.32{\pm}.49$ & $.65{\pm}.40$ \\
 & 8 & $.00$ & $.00$ & $.00$ & $.00$ \\
\addlinespace
State-value head on frozen language model & 1 & $.00$ & $.00$ & $.07{\pm}.12$ & $.35{\pm}.37$ \\
 & 2 & $.00$ & $.00$ & $.00$ & $.03{\pm}.06$ \\
 & 4 & $.00$ & $.00$ & $.00$ & $.00$ \\
 & 8 & $.00$ & $.00$ & $.00$ & $.00$ \\
\addlinespace
\quad with true consequences appended & 1 & $.00$ & $.00$ & $.01{\pm}.02$ & $.26{\pm}.30$ \\
 & 2, 4 and 8 & $.00$ & $.00$ & $.00$ & $.00$ \\
\addlinespace
Semantic world model & 1 & $.01{\pm}.02$ & $.00$ & $.00$ & $.08{\pm}.07$ \\
 & 8 & $.00$ & $.00$ & $.00$ & $.01{\pm}.01$ \\
\midrule
Language model trained on alternative steps & 1 & $\mathbf{1.00}$ & $.00$ & $.00$ & $.00$ \\
Language model, likelihood lookahead & 1 & $\mathbf{1.00}$ & $.12{\pm}.04$ & $.12{\pm}.04$ & $.12{\pm}.04$ \\
 & 2 & $\mathbf{1.00}$ & $.09{\pm}.07$ & $.09{\pm}.07$ & $.09{\pm}.07$ \\
 & 4 & $\mathbf{1.00}$ & $.10{\pm}.07$ & $.10{\pm}.07$ & $.10{\pm}.07$ \\
 & 8 & $\mathbf{1.00}$ & $.03{\pm}.06$ & $.03{\pm}.06$ & $.03{\pm}.06$ \\
\bottomrule
\end{tabular}
\end{table}

\paragraph{Accuracy at all budgets}
Table~\ref{tab:budget} lists the accuracy on longer FSA problems at every budget. At the two smallest budgets, the energy head of \method{} on the frozen language model with one imagined step solves more problems than \method{}, whereas both solve all problems from 1.25 times the shortest length on. With eight imagined steps, however, the head on the frozen language model solves no problem within 1.5 times the shortest length, while the accuracy of \method{} with the TD head changes little with the number of imagined steps. All policies solve every problem within four times the shortest length.

The ranking head of \method{} reaches a high accuracy at a similar budget. With four imagined steps and 100 problems per seed, the 10M model solves $.74{\pm}.26$ of the longer problems within 1.1 times the shortest length, $.98{\pm}.04$ within 1.25 times and all of them within 1.5 times. The 50M model solves $.61{\pm}.36$, $.94{\pm}.09$ and $.98{\pm}.03$ at these budgets and all problems within twice the shortest length.

\begin{table}[h]
\caption{Accuracy on longer FSA problems within $b$ times the shortest number of steps, as mean $\pm$ standard deviation over seeds.}
\label{tab:budget}
\centering\small
\setlength{\tabcolsep}{3.5pt}
\begin{tabular}{@{}lcccccc@{}}
\toprule
Policy & $b{=}1$ & $b{=}1.1$ & $b{=}1.25$ & $b{=}1.5$ & $b{=}2$ & $b{=}4$ \\
\midrule
Random & $.00$ & $.00$ & $.00$ & $.00$ & $.44$ & $1.00$ \\
First feasible step & $.00$ & $.00$ & $.00$ & $.00$ & $1.00$ & $1.00$ \\
Language model, 20M & $.00$ & $.00$ & $.00$ & $.06{\pm}.09$ & $.90{\pm}.07$ & $1.00$ \\
Language model, 50M & $.00$ & $.00$ & $.12{\pm}.06$ & $.16$ & $1.00$ & $1.00$ \\
Language model, 90M & $.00$ & $.00$ & $.00$ & $.01{\pm}.01$ & $.97{\pm}.04$ & $1.00$ \\
State-value head on frozen language model, 1 step & $.00$ & $.00$ & $.07{\pm}.12$ & $.35{\pm}.37$ & $.99{\pm}.02$ & $1.00$ \\
Energy head of \method{} on frozen language model, 1 step & $.80{\pm}.20$ & $.98{\pm}.02$ & $1.00$ & $1.00$ & $1.00$ & $1.00$ \\
Energy head of \method{} on frozen language model, 8 steps & $.00$ & $.00$ & $.00$ & $.00$ & $.85{\pm}.16$ & $1.00$ \\
\midrule
\method{}, goal distance & $.00$ & $.00$ & $.00$ & $.03{\pm}.02$ & $.88{\pm}.06$ & $1.00$ \\
\method{}, TD head, 1 step & $.46{\pm}.06$ & $.81{\pm}.10$ & $1.00$ & $1.00$ & $1.00$ & $1.00$ \\
\method{}, TD head, 2 steps & $.51{\pm}.03$ & $.87{\pm}.09$ & $1.00$ & $1.00$ & $1.00$ & $1.00$ \\
\method{}, TD head, 4 steps & $.49{\pm}.11$ & $.87{\pm}.10$ & $1.00$ & $1.00$ & $1.00$ & $1.00$ \\
\method{}, TD head, 8 steps & $.42{\pm}.04$ & $.85{\pm}.12$ & $1.00$ & $1.00$ & $1.00$ & $1.00$ \\
\bottomrule
\end{tabular}
\end{table}

\begin{figure}[t]
    \centering
    \includegraphics[width=\linewidth]{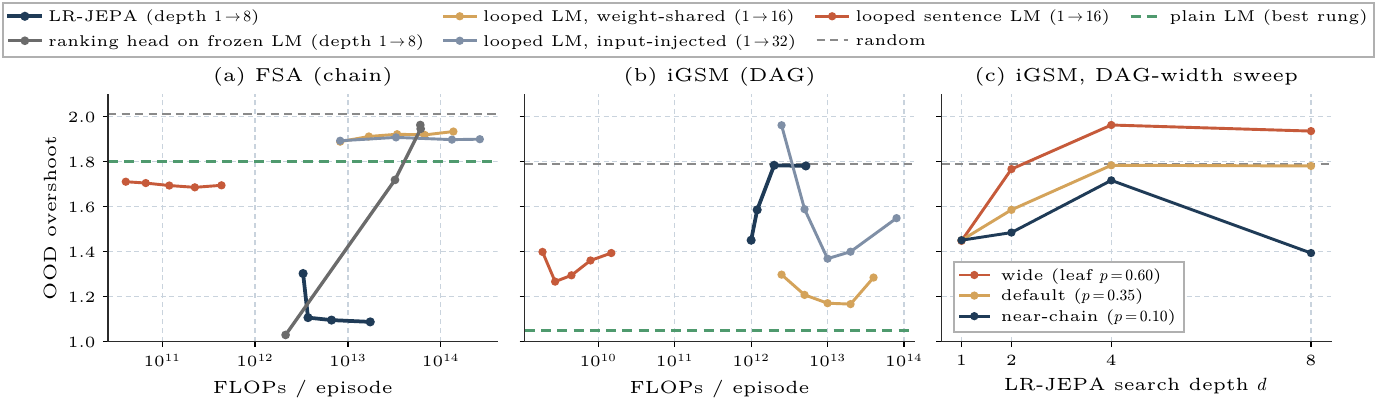}
    \caption{Mean overshoot against the estimated number of FLOPs per episode on longer FSA problems (left and center), and overshoot on iGSM by the width of the dependency graph (right). A lower overshoot is better. The results of \method{} use the earlier version of the world model, and the dashed lines mark the random policy (grey) and the language model (green).}
    \label{fig:flops}
\end{figure}

\paragraph{Computational cost at inference}
Figure~\ref{fig:flops} compares the model families by the estimated number of FLOPs per episode. On FSA, the overshoot of \method{} with the ranking head decreases when the search becomes deeper and thus more expensive. The looped language model, in contrast, does not improve when it uses up to $1.4\times10^{14}$ FLOPs. For every number of iterations from 1 to 32 and in both variants, it solves none of the longer problems within 1.5 times the shortest length and between 80 and 97 percent of them within twice the shortest length, so that additional iterations do not increase its accuracy.

\paragraph{Variants of the goal and of the counterfactual data}
For two further variants of \method{} with the ranking head, only the overshoot was recorded. In the first variant, the planner receives the encoding of the terminal state that is actually reached as the goal embedding $z_g$, in place of the encoding of the context. Its overshoot on longer problems is $1.15$, $1.10$, $1.08$ and $1.08$ at one, two, four and eight imagined steps, which equals the result with the encoding of the context at every depth. In the second variant, the number of counterfactual actions per position is reduced. With 2, 8 and 26 of them, the overshoot at four imagined steps is $1.10$, $1.08$ and $1.09$ on longer problems and $1.17$, $1.15$ and $1.15$ at the trained lengths, so that a small number of counterfactual actions is already sufficient.

\paragraph{Sentence-level language model}
With 100 test problems per seed, the sentence-level language model solves every problem of the trained lengths with the shortest number of steps, while its mean overshoot on longer problems is $1.74\pm0.03$. The looped variant is also optimal at the trained lengths for every number of iterations. On longer problems, its overshoot is $1.71$, $1.71$, $1.69$, $1.69$ and $1.70$ for 1, 2, 4, 8 and 16 iterations, so that additional iterations change it by at most $0.02$.

\paragraph{Goal distance on FSA}
When \method{} plans by goal distance without an energy head, it solves $.03{\pm}.02$ of the longer FSA problems and $.03{\pm}.03$ of the problems of the trained lengths within 1.5 times the shortest length. The random policy and the policy that executes the first feasible step solve none of them.

\paragraph{Linear probes of the symbolic state}\label{sec:probes}
We examine with linear probes which information about the symbolic state of FSA is contained in the representations. The probes are ridge regressions that predict the number of remaining steps, of feasible actions and of derived facts. When the probes are trained and tested at the same lengths, the smallest language model encodes these three quantities almost exactly, with $R^2$ values of $0.99$, $1.00$ and $1.00$ at the trained lengths and of $0.94$, $0.97$ and $0.97$ on longer problems. When the probes are trained at the trained lengths and tested on longer problems, the values decrease to $0.39$, $0.71$ and $0.69$. In addition, a linear probe on the representations of the language model identifies a step of the shortest solution on longer problems with an accuracy of $0.976$. The same language model nevertheless solves none of these problems within 1.25 times the shortest length when it chooses steps by likelihood. The information that is needed for nearly optimal actions is therefore present in its representation, although the likelihood of the next step does not reflect it.

The latent states of \method{} with 10M parameters encode the same quantities less accurately, with $R^2$ between about $0.56$ and $0.64$ in both regimes, although \method{} plans nearly optimally. A randomly initialized encoder reaches between about $0.40$ and $0.55$. How well the symbolic state can be decoded linearly is therefore not indicative of how well a model plans. Nonlinear probes are less accurate than the ridge regressions on longer problems in every setting. A nonlinear probe that identifies the steps of the shortest solution from the representation of an action in its context reaches an area under the ROC curve of $1.0$ for all three encoders, including the randomly initialized one. On iGSM, the $R^2$ for the number of remaining steps is at most $0.35$ for every model.

\paragraph{Accuracy of imagined states}\label{sec:wmprobes}
To measure how accurate the world model is, we apply the predictor repeatedly along test trajectories without executing any step. We then compare the state that is imagined after $k$ steps with the encoding of the true successor and with the encodings of three alternative successors, which are the states reached by other admissible steps at the same point. The distance is the L1 distance after layer normalization. The world model in this experiment is the one trained only with prediction and SIGReg.

Table~\ref{tab:wmprobes} reports how often the imagined state is closest to the true successor. On FSA, this is the case for 89 to 96 percent of the states up to four imagined steps, compared with 31 to 46 percent without the prediction loss, without SIGReg or at initialization. Table~\ref{tab:wmerror} additionally reports the distance to the true successor. On longer FSA problems, this error remains below the mean distance between alternative successors up to eight imagined steps. On iGSM, the error is three to seven times lower than without the prediction loss.

\begin{table}[h]
\caption{Fraction of FSA states for which the state imagined after $k$ steps is closer to the true successor than to every alternative successor.}
\label{tab:wmprobes}
\centering\small
\setlength{\tabcolsep}{5pt}
\begin{tabular}{@{}lcccccccc@{}}
\toprule
 & \multicolumn{4}{c}{Trained lengths} & \multicolumn{4}{c}{Longer problems} \\
\cmidrule(lr){2-5}\cmidrule(l){6-9}
Model & $k{=}1$ & $k{=}2$ & $k{=}4$ & $k{=}8$ & $k{=}1$ & $k{=}2$ & $k{=}4$ & $k{=}8$ \\
\midrule
Untrained encoder and predictor & $.45$ & $.34$ & $.46$ & $.34$ & $.43$ & $.42$ & $.31$ & $.39$ \\
\method{} & $\mathbf{.94}$ & $\mathbf{.96}$ & $\mathbf{.89}$ & $\mathbf{.77}$ & $\mathbf{.95}$ & $\mathbf{.95}$ & $\mathbf{.93}$ & $\mathbf{.76}$ \\
\quad without SIGReg & $.34$ & $.38$ & $.38$ & $.39$ & $.35$ & $.42$ & $.38$ & $.36$ \\
\quad without prediction & $.34$ & $.34$ & $.41$ & $.38$ & $.34$ & $.40$ & $.37$ & $.32$ \\
\bottomrule
\end{tabular}
\end{table}

\begin{table}[h]
\caption{Distance between the state imagined after $k$ steps and the encoding of the true successor, where a lower value is better. The last FSA row gives the mean distance between the encodings of alternative successors as a reference. Values with a standard deviation are means over seeds.}
\label{tab:wmerror}
\centering\small
\setlength{\tabcolsep}{6pt}
\begin{tabular}{@{}lcccc@{}}
\toprule
Model & $k{=}1$ & $k{=}2$ & $k{=}4$ & $k{=}8$ \\
\midrule
\multicolumn{5}{@{}l}{\emph{FSA, longer problems}} \\
Untrained encoder and predictor & $1.01$ & $1.03$ & $1.05$ & $1.10$ \\
\method{} & $\mathbf{0.52}\pm0.01$ & $\mathbf{0.62}\pm0.03$ & $\mathbf{0.75}\pm0.04$ & $\mathbf{0.95}\pm0.05$ \\
\quad without prediction & $1.10$ & $1.10$ & $1.10$ & $1.12$ \\
Distance between alternative successors & $0.98$ & $1.04$ & $1.06$ & $0.98$ \\
\midrule
\multicolumn{5}{@{}l}{\emph{iGSM, trained lengths}} \\
Untrained encoder and predictor & $0.54$ & $0.74$ & $0.91$ & $1.00$ \\
\method{} & $\mathbf{0.11}\pm0.08$ & $\mathbf{0.16}\pm0.12$ & $\mathbf{0.25}\pm0.20$ & $\mathbf{0.39}\pm0.31$ \\
\quad without prediction & $0.74$ & $0.97$ & $1.15$ & $1.17$ \\
\bottomrule
\end{tabular}
\end{table}

\paragraph{Ablations of the ranking head}
Table~\ref{tab:ablations} removes or replaces one component of \method{} with the ranking head at a time. The first group contains the changes after which the model solves none of the longer problems. These are the removal of the hindsight ranking, a quasimetric in place of the energy head, and all settings in which the world model is trained without the energy losses. The last of these settings trains the ranking head on an encoder and predictor that remain frozen at random initialization. When only the encoder remains frozen at random initialization, the accuracy decreases to a smaller extent, and the same holds when SIGReg replaces VICReg. All remaining changes have an effect within one standard deviation of the full model. In particular, the latent prediction loss is not necessary when the ranking head is trained jointly with the world model, whereas it is necessary for planning by goal distance (Table~\ref{tab:gd}).

\begin{table}[h]
\caption{Ablations of \method{} with the ranking head on longer FSA problems at eight imagined steps. The accuracy is given within 1.1 and 1.25 times the shortest number of steps, as mean $\pm$ standard deviation over three seeds with 100 problems each. A random policy solves no problem at either budget.}
\label{tab:ablations}
\centering\small
\setlength{\tabcolsep}{8pt}
\begin{tabular}{@{}lcc@{}}
\toprule
Model & $b{=}1.1$ & $b{=}1.25$ \\
\midrule
Full model & $.68{\pm}.31$ & $.98{\pm}.04$ \\
\midrule
Without hindsight ranking & $.00$ & $.00$ \\
Energy head replaced by a quasimetric & $.00$ & $.00$ \\
Without energy losses, trained with prediction loss only & $.00$ & $.00$ \\
Ranking head trained on a frozen world model & $.00$ & $.00$ \\
Encoder and predictor frozen at random initialization & $.00$ & $.00$ \\
\midrule
Encoder frozen at random initialization & $.35{\pm}.25$ & $.86{\pm}.23$ \\
VICReg replaced by SIGReg & $.27{\pm}.23$ & $.82{\pm}.26$ \\
Without VICReg & $.60{\pm}.32$ & $.97{\pm}.05$ \\
Without latent prediction loss & $.72{\pm}.25$ & $1.00$ \\
Without prediction loss and reconstruction of counterfactual states & $.68{\pm}.26$ & $.97{\pm}.04$ \\
Causal predictor replaced by an MLP & $.70{\pm}.08$ & $.97{\pm}.04$ \\
Without feasibility ranking & $.78{\pm}.23$ & $.99{\pm}.02$ \\
Without horizon ranking & $.66{\pm}.15$ & $.97{\pm}.05$ \\
Without goal-swap ranking & $.67{\pm}.32$ & $.99{\pm}.02$ \\
Without auxiliary language-model head & $.52{\pm}.36$ & $.91{\pm}.15$ \\
Without action decoder & $.61{\pm}.36$ & $.96{\pm}.08$ \\
Without reconstruction of counterfactual states & $.67{\pm}.33$ & $.97{\pm}.05$ \\
\bottomrule
\end{tabular}
\end{table}

\paragraph{TD head on frozen world models}
When a TD head is trained on the frozen encoder and predictor of \method{}, it solves $.99$, $1.00$ and $.90$ of the problems of the trained lengths within 1.25 times the shortest length at one, two and eight imagined steps, and $.78$, $.81$ and $.52$ of the longer problems. On an encoder and predictor that are frozen at random initialization, the same head solves $.59$, $.52$ and $.25$ at the trained lengths and $.05$, $.02$ and $.03$ on longer problems.

\paragraph{Temporal-difference learning without ranking losses}
We also train energy heads by bootstrapping alone on the earlier version of the world model, in which an EMA encoder provides the targets. We use either the update of SARSA or an expectile loss. In both cases, the mean overshoot on longer problems lies between $1.76$ and $2.04$, which is close to the value of $2.01$ for the random policy, and it hardly changes with depth. This suggests that the learned energy does not order the states by their progress. The training curves show two causes. In most cases, the TD error increases by one to two orders of magnitude during training, whereas the values collapse to a nearly constant output when the expectile is high. These heads order pairs of counterfactual outcomes correctly with an accuracy between $0.08$ and $0.66$, where chance level is $0.5$, compared with $0.87$ to $0.93$ for the contrastive ranking head.

\FloatBarrier
\section{Overshoot and additional planning experiments}
\label{app:overshoot}

\paragraph{Overshoot}
In addition to the accuracy, we report the overshoot, which is the number of executed steps divided by the necessary number on solved episodes, so that $1.00$ is optimal. Tables~\ref{tab:gd-ovs} to~\ref{tab:ablations-ovs} contain the overshoot for the evaluation episodes of the main text. A random policy has an overshoot close to 2, because every policy eventually solves the problem within the limit of four times the necessary length. Accuracy separates the policies more clearly, since it also specifies how many problems a policy solves within a given number of steps.

Table~\ref{tab:gd-ovs} shows the results of planning by goal distance. For iGSM, we evaluated a second set of problems with the same numbers of steps as in training, on which the overshoot of every policy differs by at most $0.07$ from the value in the table. Table~\ref{tab:depth-ovs} shows the overshoot on longer problems by the number of imagined steps. At the trained lengths, the TD head reaches the optimal overshoot of $1.00$ at one, two, four and eight imagined steps.

Table~\ref{tab:gd-full} lists the accuracy of planning by goal distance on iGSM together with the reference policies that do not plan by goal distance, including the problems with 10 to 15 steps.

\begin{table}[h]
\caption{Accuracy on iGSM within $b$ times the shortest number of steps, as mean $\pm$ standard deviation over seeds. Longer problems require 10 to 15 steps on larger graphs. The first group compares encoders under planning by goal distance, and the second group lists policies that do not plan by goal distance. Bold values mark the highest accuracy within each group.}
\label{tab:gd-full}
\centering\small
\setlength{\tabcolsep}{6pt}
\begin{tabular}{@{}lcccc@{}}
\toprule
 & \multicolumn{3}{c}{Trained lengths} & Longer problems \\
\cmidrule(lr){2-4}\cmidrule(l){5-5}
Policy & $b{=}1$ & $b{=}1.25$ & $b{=}1.5$ & $b{=}1.5$ \\
\midrule
\multicolumn{5}{@{}l}{\emph{Planning by goal distance}} \\
Untrained encoder & $.11$ & $.22$ & $.38$ & $.03$ \\
\method{} without SIGReg & $.10{\pm}.04$ & $.17{\pm}.03$ & $.35{\pm}.01$ & $.02{\pm}.01$ \\
\method{} without prediction & $.09{\pm}.03$ & $.20{\pm}.03$ & $.37{\pm}.04$ & $.03{\pm}.01$ \\
\method{} & $\mathbf{.17{\pm}.04}$ & $\mathbf{.27{\pm}.06}$ & $\mathbf{.52{\pm}.08}$ & $\mathbf{.05{\pm}.02}$ \\
\midrule
\multicolumn{5}{@{}l}{\emph{Reference policies}} \\
Random & $.09$ & $.22$ & $.36$ & $.02$ \\
First feasible computation & $.24$ & $.38$ & $.55$ & $\mathbf{.13}$ \\
Language models trained on gold solutions & $\mathbf{.70{\pm}.08}$ & $\mathbf{.80{\pm}.06}$ & $\mathbf{.89{\pm}.05}$ & $\mathbf{.13{\pm}.02}$ \\
\bottomrule
\end{tabular}
\end{table}

\begin{table}[h]
\caption{Overshoot of planning by goal distance, as mean $\pm$ standard deviation over seeds. The optimal value is 1.00. For the language models on FSA, the range over the three model sizes is given.}
\label{tab:gd-ovs}
\centering\small
\setlength{\tabcolsep}{3pt}
\begin{tabular}{@{}lcccc@{}}
\toprule
 & \multicolumn{2}{c}{FSA} & \multicolumn{2}{c}{iGSM} \\
\cmidrule(lr){2-3}\cmidrule(l){4-5}
Policy & Trained lengths & Longer problems & Trained lengths & Longer problems \\
\midrule
Random & $2.02$ & $2.01$ & $1.81$ & $2.26$ \\
First feasible step & $1.93$ & $1.96$ & $1.61$ & $\mathbf{2.00}$ \\
Untrained encoder & $1.98$ & $1.96$ & $1.79$ & $2.26$ \\
Language models & $\mathbf{1.00}$ & $1.80$ to $1.91$ & $\mathbf{1.16\pm0.06}$ & $2.01\pm0.03$ \\
\midrule
\method{}, goal distance & $1.84\pm0.03$ & $1.83\pm0.02$ & $1.62\pm0.06$ & $2.18\pm0.04$ \\
\quad without SIGReg & $1.96\pm0.01$ & $1.91\pm0.01$ & $1.80\pm0.03$ & $2.26\pm0.03$ \\
\quad without prediction & $1.96\pm0.02$ & $1.95\pm0.01$ & $1.79\pm0.03$ & $2.23\pm0.03$ \\
\bottomrule
\end{tabular}
\end{table}

\begin{table}[h]
\caption{Overshoot on longer FSA problems by the number of imagined steps, as means over seeds. Lookahead by likelihood at eight steps was evaluated on 10 problems per seed. A random policy has an overshoot of $2.01$, and the language models without lookahead have an overshoot of $1.80$ to $1.91$.}
\label{tab:depth-ovs}
\centering\small
\setlength{\tabcolsep}{4pt}
\begin{tabular}{@{}l*{4}{>{\centering\arraybackslash}p{1.1cm}}@{}}
\toprule
 & \multicolumn{4}{c}{Imagined steps} \\
\cmidrule(l){2-5}
Policy & 1 & 2 & 4 & 8 \\
\midrule
Language model, likelihood lookahead & $1.84$ & $1.83$ & $1.81$ & $1.82$ \\
State-value head on frozen language model & $1.57$ & $1.86$ & $2.02$ & $2.03$ \\
\quad with true consequences appended & $1.62$ & $1.96$ & $2.04$ & $2.03$ \\
Semantic world model & $1.85$ & $1.78$ & $1.81$ & $1.83$ \\
\midrule
\method{}, ranking head & $1.22$ & $1.11$ & $1.10$ & $1.09$ \\
\method{}, TD head & $\mathbf{1.05}$ & $\mathbf{1.04}$ & $\mathbf{1.04}$ & $\mathbf{1.05}$ \\
\bottomrule
\end{tabular}
\end{table}

\begin{table}[h]
\caption{Overshoot on FSA for all model families, as mean $\pm$ standard deviation over seeds. The ranking head of \method{} uses four imagined steps. The energy heads trained by bootstrapping alone use the earlier version of the world model with an EMA encoder.}
\label{tab:fsa-ovs}
\centering\small
\setlength{\tabcolsep}{6pt}
\begin{tabular}{@{}lcc@{}}
\toprule
Model & Trained lengths & Longer problems \\
\midrule
Language model, 20M & $1.00\pm0.00$ & $1.88\pm0.04$ \\
Language model, 50M & $1.00\pm0.00$ & $1.80\pm0.04$ \\
Language model, 90M & $1.00\pm0.00$ & $1.91\pm0.04$ \\
Looped language model, shared weights & $1.00\pm0.00$ & $1.89\pm0.08$ \\
Looped language model, input fed into every iteration & $1.00\pm0.00$ & $1.89\pm0.04$ \\
Sentence-level language model & $1.00\pm0.00$ & $1.74\pm0.03$ \\
Looped sentence-level language model & $1.00\pm0.00$ & $1.69\pm0.05$ \\
Energy head of \method{} on frozen language model, 1 step & $1.00\pm0.00$ & $\mathbf{1.01\pm0.01}$ \\
\midrule
\method{}, ranking head, 10M & $1.13\pm0.03$ & $1.09\pm0.04$ \\
\method{}, ranking head, 20M & $1.13\pm0.03$ & $1.17\pm0.12$ \\
\method{}, ranking head, 50M & $1.16\pm0.03$ & $1.11\pm0.03$ \\
\method{}, ranking head, 90M & $1.40\pm0.31$ & $1.45\pm0.34$ \\
\midrule
\method{}, bootstrapping alone with SARSA & $1.95\pm0.05$ & $1.93\pm0.06$ \\
\method{}, bootstrapping alone with an expectile loss & $2.02\pm0.02$ & $2.02\pm0.02$ \\
\method{}, TD head, 2 steps & $1.00$ & $1.04$ \\
\bottomrule
\end{tabular}
\end{table}

\begin{table}[h]
\caption{Overshoot of the baselines on FSA by the number of imagined steps, as mean $\pm$ standard deviation over seeds. The random policy has an overshoot of $2.02$ at the trained lengths and of $2.01$ on longer problems.}
\label{tab:baselines-ovs}
\centering\small
\setlength{\tabcolsep}{6pt}
\begin{tabular}{@{}lccc@{}}
\toprule
Policy & Steps & Trained lengths & Longer problems \\
\midrule
Energy head of \method{} on frozen language model & 1 & $1.00\pm0.00$ & $1.01\pm0.01$ \\
 & 2 & $1.33\pm0.26$ & $1.39\pm0.27$ \\
 & 4 & $1.77\pm0.17$ & $1.83\pm0.16$ \\
 & 8 & $1.86\pm0.09$ & $1.93\pm0.06$ \\
\addlinespace
State-value head on frozen language model & 1 & $1.76\pm0.08$ & $1.57\pm0.17$ \\
 & 2 & $1.93\pm0.05$ & $1.86\pm0.14$ \\
 & 4 & $2.03\pm0.01$ & $2.02\pm0.01$ \\
 & 8 & $2.05\pm0.00$ & $2.03\pm0.00$ \\
\addlinespace
\quad with true consequences appended & 1 & $1.74\pm0.11$ & $1.62\pm0.15$ \\
 & 2 & $1.97\pm0.04$ & $1.96\pm0.03$ \\
 & 4 & $2.06\pm0.01$ & $2.04\pm0.00$ \\
 & 8 & $2.06\pm0.01$ & $2.03\pm0.00$ \\
\midrule
Language model trained on alternative steps & 1 & $1.00$ & $2.04$ \\
Language model, likelihood lookahead & 1 & $1.00\pm0.00$ & $1.84\pm0.03$ \\
 & 2 & $1.00\pm0.00$ & $1.83\pm0.09$ \\
 & 4 & $1.00\pm0.00$ & $1.81\pm0.09$ \\
 & 8 & $1.00\pm0.00$ & $1.82\pm0.09$ \\
\bottomrule
\end{tabular}
\end{table}

\begin{table}[h]
\caption{Overshoot for the ablations of \method{} with the ranking head on longer FSA problems at eight imagined steps, as mean $\pm$ standard deviation over seeds. The random policy has an overshoot of $2.01$.}
\label{tab:ablations-ovs}
\centering\small
\setlength{\tabcolsep}{8pt}
\begin{tabular}{@{}lc@{}}
\toprule
Model & Overshoot \\
\midrule
Full model & $1.09\pm0.04$ \\
\midrule
Without hindsight ranking & $1.88\pm0.10$ \\
Energy head replaced by a quasimetric & $2.01\pm0.03$ \\
Without energy losses, trained with prediction loss only & $1.87\pm0.10$ \\
Ranking head trained on a frozen world model & $1.89\pm0.09$ \\
Encoder and predictor frozen at random initialization & $1.73\pm0.09$ \\
\midrule
Encoder frozen at random initialization & $1.15\pm0.07$ \\
VICReg replaced by SIGReg & $1.17\pm0.07$ \\
Without VICReg & $1.10\pm0.05$ \\
Without latent prediction loss & $1.08\pm0.03$ \\
Without prediction loss and reconstruction of counterfactual states & $1.09\pm0.04$ \\
Causal predictor replaced by an MLP & $1.08\pm0.02$ \\
Without feasibility ranking & $1.06\pm0.04$ \\
Without horizon ranking & $1.08\pm0.02$ \\
Without goal-swap ranking & $1.10\pm0.04$ \\
Without auxiliary language-model head & $1.12\pm0.07$ \\
Without action decoder & $1.10\pm0.05$ \\
Without reconstruction of counterfactual states & $1.10\pm0.05$ \\
\bottomrule
\end{tabular}
\end{table}

\paragraph{Planning without feedback from the environment}
In the main experiments, the environment returns the consequence of every executed step and then lists the steps that are admissible next. We also let \method{} plan a complete FSA proof without this feedback. In this case, the candidates are all rules with premises that already appear in the text, the goal distance selects among them, and the finished proof is checked symbolically afterwards. All proofs are valid and reach the goal. Their overshoot is $1.84$ at the trained lengths and $1.83$ on longer problems, which equals the result with the environment, while a random choice among the same candidates gives $2.03$ and $2.02$. Since the test of the premises is symbolic, this experiment removes the feedback of the environment but still relies on a filter for the candidate steps.

\paragraph{Deeper search by goal distance on FSA}
Table~\ref{tab:fsadeep} repeats this experiment for planning by goal distance on FSA problems with 11 to 16 and with 17 to 24 layers, where the candidate sequences are again restricted to symbolically feasible steps. On problems with 11 to 16 layers, the overshoot decreases up to 32 imagined steps, while on problems with 17 to 24 layers it first increases at two steps and then decreases. These results are based on one training run. Moreover, the restriction to feasible sequences provides more information the longer the sequences become, so that the improvement at large depths cannot be attributed to the predictor alone.

\begin{table}[h]
\caption{Overshoot of planning by goal distance on FSA by the number of imagined steps for one training run. The candidate sequences are restricted to feasible steps.}
\label{tab:fsadeep}
\centering\small
\setlength{\tabcolsep}{6pt}
\begin{tabular}{@{}lcccccc@{}}
\toprule
 & \multicolumn{6}{c}{Imagined steps} \\
\cmidrule(l){2-7}
Problems & 1 & 2 & 4 & 8 & 16 & 32 \\
\midrule
11 to 16 layers & $1.91$ & $1.77$ & $1.72$ & $1.69$ & $1.57$ & $\mathbf{1.39}$ \\
17 to 24 layers & $1.81$ & $1.87$ & $1.81$ & $1.76$ & $1.71$ & $\mathbf{1.59}$ \\
\bottomrule
\end{tabular}
\end{table}

\FloatBarrier
\section{Proof of concept on natural text}
\label{app:nlpoc}

The environments of the main experiments provide the admissible steps and their consequences. To test whether the training objective and the planning protocol can also be applied to open text, we train a decoder with 124M parameters (12 layers, width 768, 12 heads, context of 1024 tokens) on FineWeb-Edu for 12000 steps. The training combines two objectives. The first is the usual prediction of the next token, while the second is a variant of \method{} at the level of sentences. In this variant, the latent state is a projection of the encoder output at the end of a sentence, and the action is a projection of the mean token embedding of the next sentence. A predictor then maps the state and the action to the latent state at the end of that next sentence. The target is produced by the same encoder, which continues to be trained, and SIGReg with weight $0.05$ acts on the latent states at all sentence ends. The combined latent objective enters the loss with weight $0.1$. For comparison, we train a language model of the same size without this objective.

\paragraph{Language modelling}
The validation perplexity is $40.6\pm0.4$ for \method{} and $38.3\pm0.1$ for the language model, which means that the additional objective increases the perplexity by 2.3 points at this model size.

\paragraph{Selection of continuations with a goal}
We take 500 held-out documents and cut each of them at the end of a sentence. The goal is the latent state that the evaluated model assigns to the true text one sentence later. A separate language model, which is the same for all evaluated models, samples 16 continuations with nucleus sampling at $p=0.95$. \method{} then imagines the end state of every continuation with its predictor and selects the one with the smallest distance to the goal, while the true continuation is not among the candidates. Table~\ref{tab:nlpoc} reports two measures. The first is the unigram F1 score between the selected continuation and the true text. The second is the distance between the goal and the encoding of the selected continuation, divided by the mean of this distance over the 16 candidates, so that a random selection obtains a ratio of one.

The continuations that \method{} selects end at $0.16$ times the mean distance of the candidates, and their F1 score is $0.06$ higher than that of a random selection. In contrast, the selection by log-probability receives no information about the goal and obtains a lower F1 score than the random selection. Its selected continuations also end more than twice as far from the goal as the average candidate. Without SIGReg, the selection falls to the level of the random one, which agrees with the results on FSA and iGSM.

In this experiment, a language model proposes the candidate steps, and \method{} ranks these proposals by their imagined consequences without generating any text for them. It therefore provides a first example of the extension to open text that the section on limitations and future work describes.

\begin{table}[h]
\centering\small
\setlength{\tabcolsep}{7pt}
\caption{Selection among 16 sampled continuations of held-out FineWeb-Edu text with one imagined sentence. A higher F1 score and a lower distance ratio are better. The distance ratio is computed in the latent space of the evaluated model. For the selection by log-probability, which has no latent space of its own, it is computed in the latent space of \method{} from the continuations to which the decoder of \method{} assigns the highest log-probability. Results with several seeds are given as mean $\pm$ standard deviation.}
\label{tab:nlpoc}
\begin{tabular}{@{}lcc@{}}
\toprule
Selection & Unigram F1 & Distance ratio of the end state \\
\midrule
Random selection & $0.152$ & $1.00$ \\
Highest log-probability & $0.123$ & $2.37\pm0.07$ \\
Untrained encoder and predictor & $0.136$ & $1.07$ \\
\method{} without SIGReg & $0.148\pm0.004$ & $1.02\pm0.08$ \\
\method{} & $\mathbf{0.212\pm0.003}$ & $\mathbf{0.162\pm0.002}$ \\
\bottomrule
\end{tabular}
\end{table}

\FloatBarrier
\section{Example episodes}
\label{app:traces}

Figure~\ref{fig:examples} shows one shortened episode for each environment. In addition, the code release contains complete episodes of \method{} at depth 4 and of the language model on identical FSA problems, both at the trained lengths and on longer problems (\texttt{traces\_pw128\_id\_ood.txt}). In a representative episode on a longer problem, \method{} first executes two feasible rules that do not belong to the shortest proof and afterwards follows the shortest proof to the goal. When the language model generates its solution freely, it typically produces the correct first rule, whereas the subsequent rules are well formed but do not exist in the problem.

\begin{figure}[t]
\centering
\input{figures/fig_examples.tex}
\caption{Shortened example episodes of both environments. Text of the environment, which comprises the prompt and the consequences, is shown in \obsx{orange}, the sentences of the steps are shown in \actx{light orange italics}, and the final sentence that ends the episode is shown in \termx{green}. In FSA, the rule sentences of the prompt are also the actions.}
\label{fig:examples}
\end{figure}

\FloatBarrier
\section{Reproducibility}
\label{app:repro}

Both environments are deterministic generators that receive one seed per problem, so that every test problem can be generated again. The code is available at \url{https://github.com/Thiggel/lr-jepa} and contains the generators, the programs for training and evaluation, the configurations of the models in this paper and a table that assigns the training and evaluation commands to the reported results. The trained checkpoints are available at \url{https://huggingface.co/flaitenberger/lr-jepa}. The evaluation program writes a record of every individual episode, so that the results can be recomputed from the checkpoints.

\end{document}